# Multi-Source Adaptive Fusion for Improving the Explainability of Object Detection Models: A Multi-Criteria Framework for YOLOv8

FatemehSadat Seyedmomeni [0009-0005-9772-0593] and Mohammad Ali Keyvanrad [0000-0002-7654-1001]

1 Faculty of Electrical & Computer Engineering Malek Ashtar University of Technology Tehran,Tehran, Iran

2 Faculty of Electrical & Computer Engineering Malek Ashtar University of Technology Tehran,Tehran, Iran

f.seyedmomeni@mut.ac.ir ,keyvanrad@mut.ac.ir

**Abstract.** Post-hoc explanations of object detectors face trade-offs among spatial localization, background suppression, and causal faithfulness in multi-object scenes. This study presents an instance-aware explainability framework for YOLOv8, adapting seven classification-oriented methods and integrating five detection-specific explainers across gradient-, activation-, perturbation-, and relevance-propagation paradigms. Two refinements are introduced: Modified FullGrad-CAM++, using a weighted multi-detection objective, and Modified Local Concept Relevance Propagation (L-CRP), using a CRP-guided non-negative post-processing filter. A pixel-wise Adaptive Soft Gate is proposed to fuse Modified FullGrad-CAM++, Modified L-CRP, and Detection-Morphological Fragmental Perturbation Pyramid (DMFPP) after power normalization; it is compared with six baseline fusion strategies. Experiments use YOLOv8s on 100 multi-object images of the person class from Microsoft COCO 2017. Eight metrics assess localization, causal faithfulness, and detection-specific behavior at per-image and per-object levels, with qualitative and runtime analyses. Modified FullGrad-CAM++ improves per-image EBPG from 0.9331 to 0.9836 and Insertion from 0.6046 to 0.6321, while reducing per-object Deletion from 0.1163 to 0.0922. Modified L-CRP improves all eight metrics over standard L-CRP, raising per-image PG from 0.9683 to 0.9970 and EBPG from 0.7475 to 0.8136, while reducing Confidence Drop from 0.1383 to 0.1169. With power normalization, Adaptive Soft Gate achieves the lowest per-object inter-metric variance (0.0363) and per-image d-Min-Subset (0.1372) among evaluated fusion strategies. These findings indicate a more balanced trade-off between localization and causal faithfulness, although evaluation across more classes, datasets, and detector architectures is needed to establish generalizability.

# 1. Introduction

Recent advances in deep learning, particularly in computer vision, have led to the development of powerful models for object detection and localization in complex visual scenes[1]. By learning hierarchical representations directly from visual data, these models have achieved remarkable performance in simultaneously identifying object categories and determining their spatial coordinates. Among modern object detection architectures, single-stage detectors—most notably the You Only Look Once (YOLO) family—play a pivotal role in real-time computer vision systems due to their optimal trade-off between inference speed and detection accuracy[2], [3]. However, the increasing structural complexity of deep neural networks, coupled with their reliance on millions of trainable parameters and multi-scale latent representations, renders their internal decision-making processes opaque. Consequently, achieving high detection accuracy alone is insufficient for mission-critical applications; understanding the visual evidence underlying model predictions is essential for decision validation, failure analysis, and system reliability assessment [1], [4].

Explainable Artificial Intelligence (XAI) has emerged to address this black-box nature by providing mechanisms to interpret complex machine learning models and identify the factors driving their outputs [4]. In computer vision, post-hoc explainability methods predominantly generate saliency or attribution maps that highlight the image regions contributing to a specific prediction. These techniques can be broadly categorized into three principal paradigms: gradient- and activation-based approaches, input perturbation-based methods, and backward relevance propagation techniques. Because each family employs a distinct mathematical mechanism to extract decision evidence, the resulting saliency maps exhibit markedly different characteristics in terms of spatial focus, object coverage, background noise, and sensitivity to input perturbations. Despite their widespread adoption, evaluating these explanations based solely on visual inspection is scientifically inadequate. A saliency map may display strong visual overlap with a target object without necessarily reflecting the true causal features upon which the network relies. Therefore, a rigorous evaluation of interpretability must extend beyond qualitative visual inspection and incorporate complementary quantitative dimensions of explanation quality [5], [6].

Interpreting model decisions is substantially more challenging in object detection than in standard image classification. While a classification network outputs a single class probability vector for an entire image, an object detector generates numerous candidate predictions, each defined by spatial bounding-box coordinates, an objectness score, and a class probability distribution. Furthermore, modern detectors such as YOLOv8 utilize multi-scale feature pyramids (PAN-FPN), decoupled detection heads, and Non-Maximum Suppression (NMS) post-processing. In multi-object scenes containing multiple instances of the same target class, an explainability method must isolate the spatial and semantic evidence associated with a specific detection instance from other co-occurring instances. Directly transferring explainability methods and evaluation protocols originally designed for image classification to object detection—without accounting for multi-branch architectures and instance-level targeting—often leads to cross-object interference, diffuse activations, or incomplete assessments of explanation quality [5].

A fundamental challenge in benchmarking XAI methods for object detection is that explanation quality cannot be reduced to a single metric. On the one hand, localization-based metrics evaluate whether the highlighted saliency regions align spatially with the ground-truth bounding box of the target object. On the other hand, causal faithfulness metrics measure the sensitivity of the model’s confidence score when high-relevance pixels are progressively removed from or inserted into the input image. Crucially, these two evaluation dimensions often exhibit an inherent trade-off and do not yield identical method rankings: an algorithm that achieves pinpoint spatial localization may perform poorly under input perturbation tests, whereas a method with high causal faithfulness may produce overly diffuse heatmaps [6], [7]. Moreover, naively combining saliency maps from different paradigms does not automatically resolve this conflict. Severe statistical heterogeneity—such as differences in numerical scales, sparsity, and activation distributions—can cause one explanation source to dominate the aggregation or amplify background noise. Accordingly, conducting a systematic multi-criteria evaluation and designing a statistically aligned, spatially adaptive fusion strategy represent two interrelated challenges in advancing the interpretability of deep object detectors [7], [8].

To address these challenges, this study proposes a unified multi-criteria framework for evaluating, refining, and adaptively fusing visual explanations for the YOLOv8 object detector in multi-object scenarios. First, twelve diverse explainability methods spanning gradient-based, perturbation-based, and relevance-propagation paradigms are adapted and integrated into an instance-aware evaluation pipeline. Second, structural and post-processing refinements are introduced to two representative methods—FullGrad-CAM++ and Local Concept Relevance Propagation (L-CRP)—to overcome single-detection dependency and suppress negative background relevance, respectively. Third, to bridge the gap between spatial localization and causal faithfulness, we combine complementary explanations from three distinct paradigms (Modified FullGrad-CAM++, Modified L-CRP, and the perturbation-based DMFPP) after investigating statistical normalization schemes, particularly power normalization. Within this ensemble framework, we propose an Adaptive Soft Gate mechanism that dynamically computes pixel-wise gating weights using a sigmoid function governed by an image-specific adaptive threshold and dispersion-based temperature parameter. Rather than applying static, uniform weights across the entire image, the proposed mechanism locally arbitrates between explanation sources and weights pairwise fused maps inversely to their spatial dispersion.

The experimental evaluation is conducted using the YOLOv8s architecture on curated **100-image multi-object subsets** from the MS COCO 2017 dataset, focusing on scenes with multiple instances of the person class under varying scales, crowd densities, partial occlusions, and background clutter. Given the substantial computational overhead of perturbation-based explanation methods and instance-level perturbation metrics, this controlled multi-instance setting enables an exhaustive comparison across twelve baseline methods, two refined algorithms, multiple normalization schemes, and seven fusion strategies using eight complementary quantitative metrics (evaluated at both the per-image and per-object levels), alongside qualitative and computational complexity analyses.

The primary contributions of this paper are summarized as follows:

- **Unified Instance-Aware XAI Toolbox for YOLOv8:** We design and implement a modular PyTorch explainability toolbox tailored to the anchor-free, multi-scale architecture of YOLOv8. The framework adapts seven classification-oriented post-hoc XAI methods (Grad-CAM, Grad-CAM++, Eigen-CAM, LIME, RISE, LRP, and CRP) to object detection—via scale-adaptive feature hooks, instance-level target scalars, and IoU-based prediction matching—and integrates them alongside five native detection explainers (FullGrad-CAM, FullGrad-CAM++, D-RISE, DMFPP, and L-CRP) to eliminate cross-object interference.
- **Algorithmic Refinements to FullGrad-CAM++ and L-CRP:** We propose **Modified FullGrad-CAM++** with a multi-detection weighted objective to improve coverage of small and co-occurring instances, raising per-image EBPG from 0.9331 to 0.9836, Insertion from 0.6046 to 0.6321, and reducing per-object Deletion from 0.1163 to 0.0922. In parallel, we introduce **Modified L-CRP** with a CRP-guided non-negative post-processing filter to suppress inhibitory background noise, achieving simultaneous gains across all eight metrics—including per-image PG (0.9683 to 0.9970), EBPG (0.7475 to 0.8136), and Confidence Drop (0.1383 to 0.1169).
- **Systematic Benchmarking of the Localization–Faithfulness Trade-off:** By evaluating all twelve baseline methods, two refined algorithms, and seven fusion strategies across eight complementary metrics (PG, EBPG, Deletion, Insertion, Confidence Drop, d-Deletion, Min-Subset, and d-Min-Subset) at both per-image and per-object levels, we empirically demonstrate the trade-off between spatial localization and causal faithfulness and establish the critical role of power normalization in aligning heterogeneous saliency distributions.
- **Adaptive Soft Gate Multi-Source Fusion:** We formulate a spatially varying three-source fusion mechanism combining Modified FullGrad-CAM++, Modified L-CRP, and DMFPP via pixel-wise sigmoid gating, adaptive thresholding, and inverse-dispersion weighting. Paired with power normalization, the proposed Adaptive Soft Gate achieves the lowest per-object inter-metric variance (0.0363) and best per-image d-Min-Subset (0.1372) across all evaluated ensemble baselines, delivering a more balanced multi-criteria profile than individual explainers (improving Insertion to 0.6518 and Deletion to 0.1015 over Modified FullGrad-CAM++, while boosting EBPG from 0.3572 to 0.7775 over DMFPP).

The remainder of this paper is organized as follows: Section 2 reviews related work on XAI methods, quantitative evaluation metrics, and explanation fusion in object detection. Section 3 details the proposed framework, the unified adaptation to YOLOv8, the algorithmic refinements to FullGrad-CAM++ and L-CRP, and the mathematical formulation of the Adaptive Soft Gate. Section 4 presents the experimental setup, quantitative and qualitative results, and computational complexity analysis. Finally, Section 5 summarizes the main findings, discusses limitations, and outlines directions for future research.

# 2. Related Work

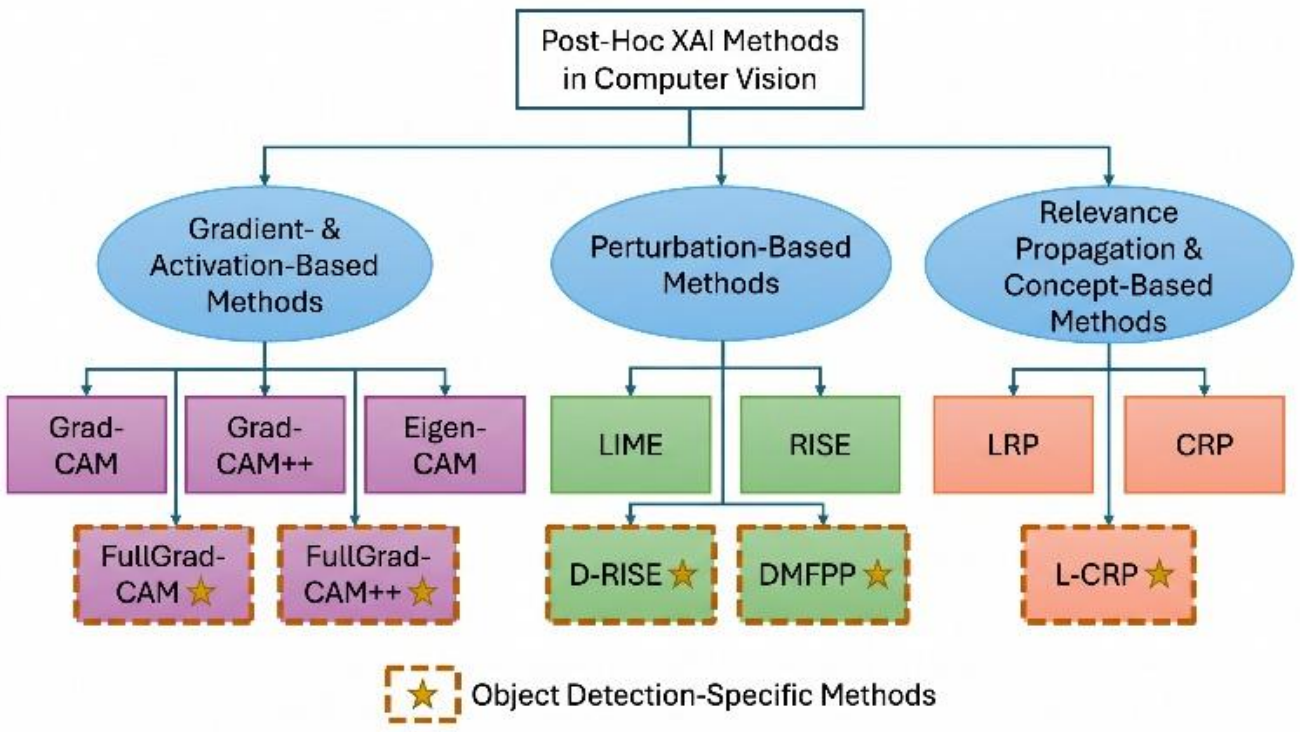

*Figure 1: Taxonomy of post-hoc Explainable AI (XAI) methods in computer vision reviewed in this study, categorized into gradient- and activation-based, perturbation-based, and relevance propagation/concept-based paradigms. Methods marked with a star (★) and dashed borders denote techniques specifically designed or extended for object detection (adapted from[9]).*

## 2.1. Gradient-Based Methods and Activation Maps

A prominent paradigm for interpreting deep convolutional neural networks (CNNs) relies on internal network activations and backpropagated gradients to identify spatial regions that drive model predictions [10]. Within this family, Gradient-weighted Class Activation Mapping (Grad-CAM), introduced by Selvaraju et al. [10], generates class-discriminative localization maps without requiring architectural modifications or model retraining. Given a target class score $y^c$, Grad-CAM computes the gradients of $y^c$ with respect to the feature activation maps $A^k \in \mathbb{R}^{u \times v}$ of a selected convolutional layer. These gradients are globally pooled across the spatial dimensions $(i, j)$ to obtain neuron importance weights $\alpha_k^c$:

$$\alpha_k^c = \frac{1}{Z} \sum_i \sum_j \frac{\partial y^c}{\partial A_{i,j}^k}$$

where $Z = u \times v$ denotes the spatial area of the feature map. The final saliency map is then derived via a weighted linear combination of the forward activation maps, followed by a Rectified Linear Unit (ReLU) to retain only features with a positive influence on the target class:

$$L_{\text{Grad-CAM}}^c = \text{ReLU}\left(\sum_k \alpha_k^c A^k\right)$$

Despite its computational efficiency, the uniform global averaging of gradients in Grad-CAM often suppresses fine-grained spatial details and leads to incomplete object coverage, particularly when multiple instances of the same class appear within a single image [10], [11].

To overcome this limitation, Chattopadhay et al. [11] proposed Grad-CAM++, which replaces uniform spatial pooling with a pixel-wise weighted combination of positive partial derivatives using higher-order gradients:

$$w_k^c = \sum_i \sum_j \alpha_{i,j}^{kc} \cdot \text{ReLU}\left(\frac{\partial y^c}{\partial A_{i,j}^k}\right)$$

where $\alpha_{i,j}^{kc}$ represents pixel-specific weighting coefficients derived from second- and third-order partial derivatives. While Grad-CAM++ improves object completeness in multi-instance scenarios, channel-level weight aggregation can still blur spatial boundaries in dense object detection tasks[11].

Extending gradient-based attribution specifically toward object detection and fine-grained localization, FullGrad-CAM and FullGrad-CAM++ eliminate global spatial pooling entirely by performing an element-wise multiplication ($\odot$) between the gradient tensor and the activation maps across all $N_{\text{ch}}$ channels (Figure 2) [12]. For a set of $N_{\text{obj}}$ target detections, FullGrad-CAM aggregates instance-level saliency maps as follows:

$$S_{\text{FullGrad-CAM}}^c = \sum_{m=1}^{N_{\text{obj}}} \psi\left(\text{ReLU}\left(\sum_{k=1}^{N_{\text{ch}}} \frac{\partial y_m^c}{\partial A^k} \odot A^k\right)\right)$$

where $\psi(\cdot)$ denotes spatial interpolation and normalization. FullGrad-CAM++ further refines this formulation by applying an inner ReLU operator directly to the gradients prior to element-wise multiplication, thereby filtering out negative gradient noise at the pixel level:

$$S_{\text{FullGrad-CAM++}}^c = \sum_{m=1}^{N_{\text{obj}}} \psi\left(\text{ReLU}\left(\sum_{k=1}^{N_{\text{ch}}} \text{ReLU}\left(\frac{\partial y_m^c}{\partial A^k}\right) \odot A^k\right)\right)$$

Preserving spatial resolution throughout the attribution process allows FullGrad-CAM and FullGrad-CAM++ to capture sharper object boundaries than conventional CAM variants, albeit with higher memory and computational overhead when multiple detections are evaluated [12].

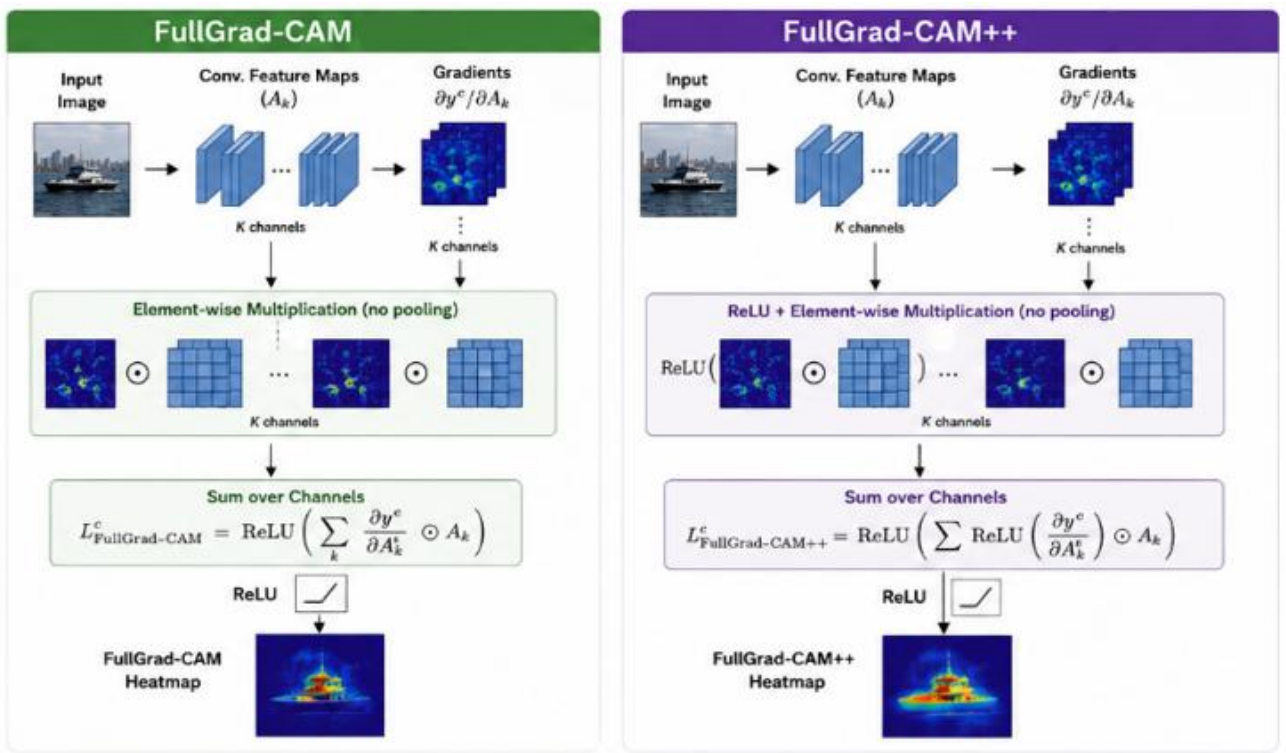

*Figure 2: Overview of FullGrad-CAM and FullGrad-CAM++ Methods.*

In contrast to gradient-dependent techniques, Muhammad and Yeasin [13] introduced Eigen-CAM, a gradient-free activation-based method that computes the principal components of the learned feature representations. By projecting the reshaped activation tensor $O' \in \mathbb{R}^{(u \cdot v) \times K}$ onto its leading singular vector via Singular Value Decomposition ($O' = U\Sigma V^\top$), Eigen-CAM generates a saliency map from the first principal component:

$$L_{\text{Eigen-CAM}} = O' v_1$$

where $v_1$ is the first column of $V$. Because Eigen-CAM requires only a single forward pass, it is computationally fast and immune to gradient saturation or noisy backpropagation. However, its inherently class-agnostic nature limits its ability to isolate instance-specific evidence in complex multi-object scenes [13].

Overall, gradient- and activation-based methods provide rapid introspection into internal network representations without requiring repeated input sampling. Nevertheless, their effectiveness in object detection depends heavily on target-layer selection across multi-scale feature pyramids, the formulation of the target scalar score prior to or after NMS, and the mitigation of background gradient leakage.

## 2.2. Perturbation-Based Methods and Input Sampling

Another major category of explainability methods estimates the importance of image regions by monitoring changes in model outputs in response to the controlled removal, masking, or modification of input regions [14]. Rather than relying on internal network gradients or feature maps, perturbation-based approaches treat the model as a black box, analyzing its behavioral sensitivity to perturbed inputs.

LIME (Local Interpretable Model-agnostic Explanations), introduced by Ribeiro et al. [14], explains a specific prediction by generating random samples in the local neighborhood of an input and fitting a simple, interpretable surrogate model (such as a sparse linear regression) to approximate the complex model's behavior locally. In computer vision applications, this typically involves perturbing superpixels or image segments. The primary advantage of LIME is its model-agnostic nature, allowing it to be applied across diverse architectures without requiring access to internal weights or gradients. However, explanation quality can be sensitive to the image segmentation algorithm, the sampling distribution around the instance, and the configuration of the surrogate model [14].

To evaluate global pixel importance without relying on superpixel segmentation, Petsiuk et al. [7] proposed RISE (Randomized Input Sampling for Explanation). RISE generates random binary masks $M_i$ to occlude portions of the input image and computes the expected model output over these masked samples via Monte Carlo sampling:

$$S(x) = \mathbb{E}[f(I \odot M) \mid M(x) = 1]$$

where $\odot$ denotes element-wise multiplication. While RISE effectively identifies regions that increase prediction confidence, it requires extensive model evaluations, incurring substantial computational overhead. Furthermore, applying RISE to object detection requires a formal definition of the target output and a rigorous metric to quantify changes across multi-object predictions[7].

Addressing the specific requirements of object detectors, Petsiuk et al. [5] introduced D-RISE (Detection-RISE). Instead of evaluating scalar class probabilities, D-RISE measures the similarity between a reference detection and the detection proposals generated from randomly masked inputs. To account for both classification and localization evidence, the weight assigned to each mask is determined by a composite similarity score $s(d_t, d_j)$ between the target detection $d_t$ and the detected proposal $d_j$:

$$s(d_t, d_j) = s_L \cdot s_P \cdot s_O$$

where $s_L = \text{IoU}(L_t, L_j)$ represents spatial overlap, $s_P = \frac{P_t \cdot P_j}{\|P_t\|\|P_j\|}$ denotes class vector cosine similarity, and $s_O = O_j$ is the objectness confidence score [5]. This multiplicative formulation ensures that a mask receives a high weight only if the resulting detection proposal preserves the correct class, maintains high confidence, and overlaps spatially with the target object. While D-RISE successfully extends black-box explainability to object detectors, its sampling-based nature remains computationally demanding [5].

To improve upon random mask sampling, recent studies have explored content-aware perturbation techniques such as DMFPP (Detection-Morphological Fragmental Perturbation Pyramid) [15]. Unlike D-RISE, which relies on uniform random binary masks, DMFPP utilizes multi-scale morphological image segmentation to generate content-aware coherent fragments as perturbation units. By respecting natural image boundaries and homogeneous regions during masking, DMFPP reduces high-frequency background noise and improves the spatial precision of the resulting saliency maps, while adopting a similar composite similarity framework to match object detection proposals [15].

In summary, perturbation-based methods offer robust, model-agnostic frameworks for investigating model behavior through empirical input manipulation [5], [14], [15]. However, their high computational cost and sensitivity to perturbation strategies (such as mask density or segmentation granularity) highlight the importance of balancing black-box sampling approaches with efficient gradient- and propagation-based techniques when evaluating complex object detectors [7], [15].

## 2.3. Relevance Propagation Methods and Concept-Based Explanations

Beyond gradient- and perturbation-based paradigms, backward relevance propagation methods decompose a network's prediction by redistributing the output score layer by layer back to the input space [16]. Layer-wise Relevance Propagation (LRP) formalizes this process by enforcing a relevance conservation (completeness) principle, ensuring that the total relevance assigned to the components of any layer matches the network's output $f(x)$[16]:

$$f(x) \approx \sum_{i} R_i^{(l)} = \sum_{p} R_p^{(1)}$$

where $R_p^{(1)}$ denotes the relevance score attributed to pixel $p$ in the input layer, and inter-layer redistribution is governed by $R_i^{(l)} = \sum_j R_{i \leftarrow j}^{(l,l+1)}$. By utilizing specialized propagation rules—such as LRP-$\epsilon$ to absorb numerical noise and LRP-$\alpha\beta$ to separate positive (excitatory) and negative (inhibitory) evidence—LRP produces high-resolution pixel-level attributions. However, standard LRP generates purely local heatmaps that do not disentangle the high-level semantic concepts learned by intermediate convolutional channels[16], [17].

Building upon LRP, Achtibat et al. [17] introduced Concept Relevance Propagation (CRP) to bridge local pixel attribution and global concept-based interpretability. Assuming that individual channels in intermediate layers encode distinct semantic concepts, CRP performs conditional relevance propagation by restricting backward flow to a specific subset of concept-related channels $\theta_l$ at layer $l$:

$$R_{i \leftarrow j}^{(l-1,l)}(x \mid \theta \cup \theta_l) = \frac{z_{ij}}{z_j} \sum_{c_l \in \theta_l} \delta_{jc_l} R_j^{(l)}(x \mid \theta)$$

where $z_{ij}$ represents the forward contribution of neuron $i$ to neuron $j$, $z_j = \sum_i z_{ij}$, and $\delta_{jc_l}$ is the Kronecker delta selecting channel $c_l$ [17]. Combined with Relevance Maximization (RelMax) to retrieve representative reference samples for each latent concept, CRP answers not only where the model looks, but what visual concepts drive its prediction [17].

To extend concept-conditioned explanations from image classification to structured-output tasks such as object detection and semantic segmentation, Dreyer et al. [18] proposed Local Concept Relevance Propagation (L-CRP). In object detection, where multiple bounding boxes and class predictions co-exist, L-CRP initializes backward relevance propagation specifically for an individual target bounding box $k$ and target class $y$ at the final detection layer $L$:

$$R_{(b,c)}^{(L)} = \delta_{bk} \delta_{cy} f_{(b,c)}(x)$$

where $f_{(b,c)}(x)$ denotes the detector's output score for box $b$ and class $c$ [18]. While L-CRP enables object-specific, concept-aware attribution with high spatial resolution, its unfiltered propagation in complex multi-object scenes can still accumulate negative relevance responses or low-amplitude background artifacts from non-target regions. In Section 3.4, we address this limitation by introducing a CRP-guided post-processing refinement that suppresses inhibitory background relevance while preserving the theoretical conservation structure of the positive evidence.

## 2.4. Quantitative Evaluation of Explainability in Object Detection

Evaluating explainability methods solely through visual inspection of heatmaps is scientifically insufficient, as a visually appealing saliency map does not necessarily reflect the true internal evidence driving the detector's predictions [6], [7]. Consequently, a rigorous benchmark requires quantitative metrics that evaluate complementary dimensions of explanation quality, including spatial localization, causal faithfulness, and feature compactness in multi-object scenes. As illustrated in **Figure 3**, this study employs eight quantitative metrics categorized into three functional groups:

**1) Localization-Based Metrics:** These metrics evaluate the spatial alignment between the generated saliency map $L^c$ and the ground-truth bounding box ($B_{gt}$) of the target object.

- **Pointing Game (PG) (↑):** PG identifies the spatial coordinates of the maximum saliency value in the explanation map and checks whether it falls within the target object's bounding box. Recording a hit when the maximum point lies inside $B_{gt}$ and a miss otherwise, localization accuracy across the evaluated instances is defined as:

$$\text{PG} = \frac{\text{Hits}}{\text{Hits} + \text{Misses}}$$

While PG provides an intuitive measure of peak localization accuracy, it evaluates only a single pixel and ignores the broader spatial distribution of the heatmap [19].

- **Energy-Based Pointing Game (EBPG) (↑):** Expanding upon PG, EBPG measures the proportion of total saliency energy concentrated within the target bounding box relative to the entire image[20]:

$$\text{EBPG} = \frac{\sum_{(i,j)\in B_{\text{gt}}} L^c(i,j)}{\sum_{(i,j)\in B_{\text{gt}}} L^c(i,j) + \sum_{(i,j)\notin B_{\text{gt}}} L^c(i,j)}$$

By accounting for the entire spatial distribution of relevance, EBPG is more robust to isolated high-intensity noise and penalizes diffuse background activations.

**2) Causal Faithfulness Metrics:** Rather than relying on ground-truth bounding boxes, faithfulness metrics perturb the input image based on pixel rankings $\pi_1, \ldots, \pi_k$ in the saliency map to measure the actual causal impact of highlighted regions on the model's prediction score $f_c(X)$.

- **Deletion (↓):** The Deletion metric progressively removes top-ranked salient pixels from the input image—replacing them with a baseline value—and tracks the resulting decay in target-class confidence [7]. A faithful explanation causes a sharp, immediate drop in confidence when critical pixels are removed, yielding a smaller Area Under the Deletion Curve ($\text{AUC}_{\text{del}}$).
- **Insertion (↑):** Serving as the complement to Deletion, Insertion progressively restores the most salient pixels onto a blank or blurred baseline image $X_0$[7]. If the saliency map accurately captures the discriminative evidence supporting the detection, confidence rises rapidly, resulting in a larger Area Under the Insertion Curve ($\text{AUC}_{\text{ins}}$).
- **Confidence Drop (↓):** This metric quantifies the loss in detection confidence when the input image is masked by the normalized explanation map $M$

(retaining only the highlighted salient regions) relative to the original unmasked input $X$ [20]:

$$\text{Confidence Drop} = \max\left(0, f_c(X) - f_c(X \odot M)\right)$$

A lower Confidence Drop indicates that the regions preserved by the explanation map are sufficient to maintain the detector's original confidence, reflecting higher alignment with the model's decision logic.

**3) Multi-Object Detection-Specific Metrics:** Standard perturbation metrics do not explicitly account for bounding-box shifts or multi-instance interference in object detectors. Following Andrés et al. [15], we incorporate three detection-aware metrics:

- **d-Deletion (↓):** Extending Deletion to multi-object detection, d-Deletion tracks both the target class probability and the spatial overlap (IoU) of predicted bounding boxes across progressive pixel removals, computing the AUC of the maximum composite detection similarity score $\max_j s\left(d_t, d_j^{(k)}\right)$ [15].
- **Minimum Subset (Min-Subset) (↓):** Min-Subset measures explanation compactness by identifying the minimum fraction of top-ranked salient pixels $M_k$ whose perturbation is sufficient to alter the model's classification decision [15]:

$$\text{Min-Subset} = \min\{k \mid f(I \odot M_k) \neq f(I)\}$$

A smaller value indicates that the explanation successfully isolates a highly compact subset of decisive causal features.

- **d-Min-Subset (↓):** Generalizing Min-Subset to object detection, d-Min-Subset defines a decision change as either a class label flip ($c_j^{(k)} \neq c_t$) or a spatial localization drift where the bounding-box overlap drops below a threshold $\gamma$ ($\text{IoU}\left(d_t, d_j^{(k)}\right) < \gamma$)[15]:

$$\text{d-Min-Subset} = \min\left\{k \mid c_j^{(k)} \neq c_t \ \text{ or } \ \text{IoU}\left(d_t, d_j^{(k)}\right) < \gamma\right\}$$

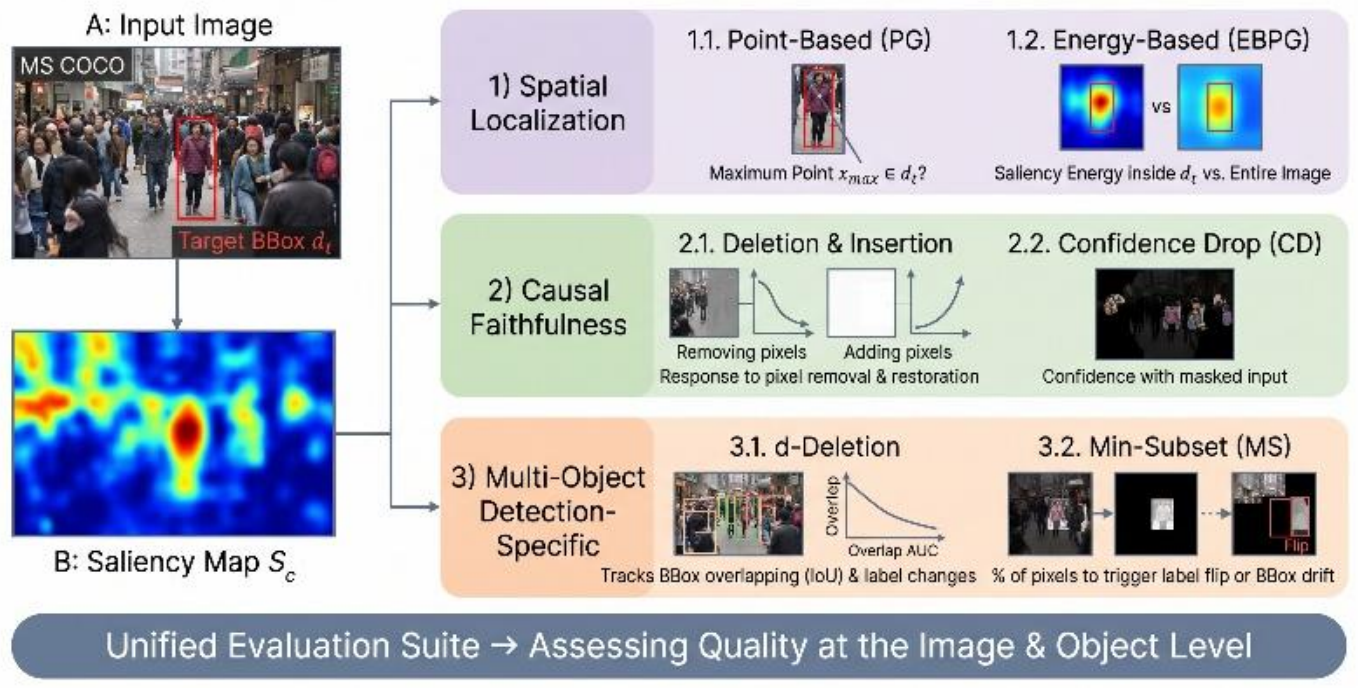

*Figure 3: Simplified workflow of the quantitative evaluation framework for object detection saliency maps. The pipeline assesses map quality across three streamlined categories: (1) Spatial Localization (PG and EBPG) comparing highlighted regions with the target bounding box $d_t$; (2) Causal Faithfulness (Deletion, Insertion, and Confidence Drop) measuring model prediction sensitivity to pixel perturbations; and (3) Multi-Object Detection-Specific metrics*

*(d-Deletion and Min-Subset variants) tracking bounding-box overlap (IoU) stability and decision changes.*

Crucially, no single metric can independently capture the overall quality of an explanation. For example, a saliency map may achieve a perfect PG score by placing a single maximum pixel inside the bounding box while exhibiting severe background noise (low EBPG) or failing to capture the causal features driving the prediction (poor Deletion and Min-Subset scores). Conversely, a perturbation-based map may achieve strong causal faithfulness while producing overly diffuse spatial boundaries. Therefore, joint multi-criteria evaluation is essential to expose the inherent trade-offs between spatial localization, compactness, and behavioral faithfulness.

## 2.5. Multi-Source Explanation Fusion and Research Gap

Because gradient-based, perturbation-based, and relevance-propagation methods operate through fundamentally distinct mathematical mechanisms, the saliency maps they generate exhibit severe statistical and structural heterogeneity [8]. Specifically, backward relevance-propagation methods such as L-CRP typically yield sparse, highly skewed distributions with sharp peaks and extensive zero-valued background regions. Conversely, gradient-based methods like FullGrad-CAM++ produce continuous, broader activations that may include boundary outliers, whereas perturbation-based techniques such as DMFPP generate smoother spatial coverage often accompanied by low-amplitude contextual noise. Consequently, naively combining explanation maps without statistical alignment causes sources with larger numerical scales or broader spatial distributions to dominate the fused output, masking fine-grained causal evidence from sparser sources [8].

Recently, ensemble explainability frameworks—such as NormEnsembleXAI [8] and attention-based aggregation schemes [21]— have been explored in image classification and captioning to combine multiple attribution maps using statistical operators (e.g., mean, maximum, minimum, or global quality weighting) after scale normalization [22]. While these studies demonstrate that multi-source fusion can mitigate the variance and structural biases of individual explainers, existing ensemble strategies rely predominantly on static operations or uniform, image-level weights. In complex multi-object detection scenarios, however, the relative reliability of different explanation paradigms varies across spatial locations depending on object scale, partial occlusion, inter-object overlap, and background clutter. A static global fusion rule cannot simultaneously suppress localized gradient noise in the background and preserve compact causal relevance inside small or overlapping bounding boxes.

Overall, a critical review of the literature reveals three primary research gaps in the interpretability of modern object detectors:

1. **Lack of Unified Instance-Level Benchmarks for Modern Single-Stage Detectors:** Most post-hoc explainability methods were originally formulated for single-label image classification. Adapting diverse XAI paradigms to anchor-free, multi-scale architectures such as YOLOv8 requires overcoming non-trivial challenges, including instance-specific target scalar definition, multi-head feature selection, and prediction tracking across Non-Maximum Suppression (NMS).

2. **Structural Limitations in Multi-Object Attribution:** Existing object-level gradient methods (e.g., standard FullGrad-CAM++) often rely on a single top-ranked detection score, leading to incomplete coverage of small or co-occurring instances, while concept-propagation methods (e.g., L-CRP) can retain inhibitory negative relevance that degrades spatial clarity in cluttered scenes.
3. **Absence of Spatially Adaptive Multi-Paradigm Fusion:** Prior studies rarely investigate the inherent trade-off between spatial localization accuracy and causal faithfulness across all three major XAI families simultaneously. More importantly, there is a lack of pixel-wise, data-driven fusion mechanisms capable of dynamically arbitrating between heterogeneous explanation sources based on local activation statistics and spatial dispersion.

To bridge these gaps, the next section introduces our unified multi-criteria explainability framework for YOLOv8, detailing our structural refinements to FullGrad-CAM++ and L-CRP, statistical normalization strategies, and the proposed Adaptive Soft Gate fusion mechanism.

# 3. Proposed Method

## 3.1. Overall Architecture of the Proposed Framework

In this study, we propose a unified, multi-source explainability framework designed to generate, normalize, adaptively fuse, and quantitatively evaluate instance-level visual explanations for the YOLOv8 object detector. The core premise of the framework is to harness the complementary strengths of distinct explainability paradigms—gradient-based localization, concept-driven relevance propagation, and perturbation-based behavioral analysis—thereby mitigating the structural biases and failure modes inherent to any single attribution method. As illustrated in Figure 4, the proposed pipeline comprises five modular components: (1) object detection and target instance selection, (2) multi-paradigm explanation map generation, (3) spatial alignment and statistical normalization, (4) multi-source fusion (comparing baseline ensemble operators against our proposed pixel-wise **Adaptive Soft Gate** mechanism), and (5) multi-criteria quantitative evaluation.

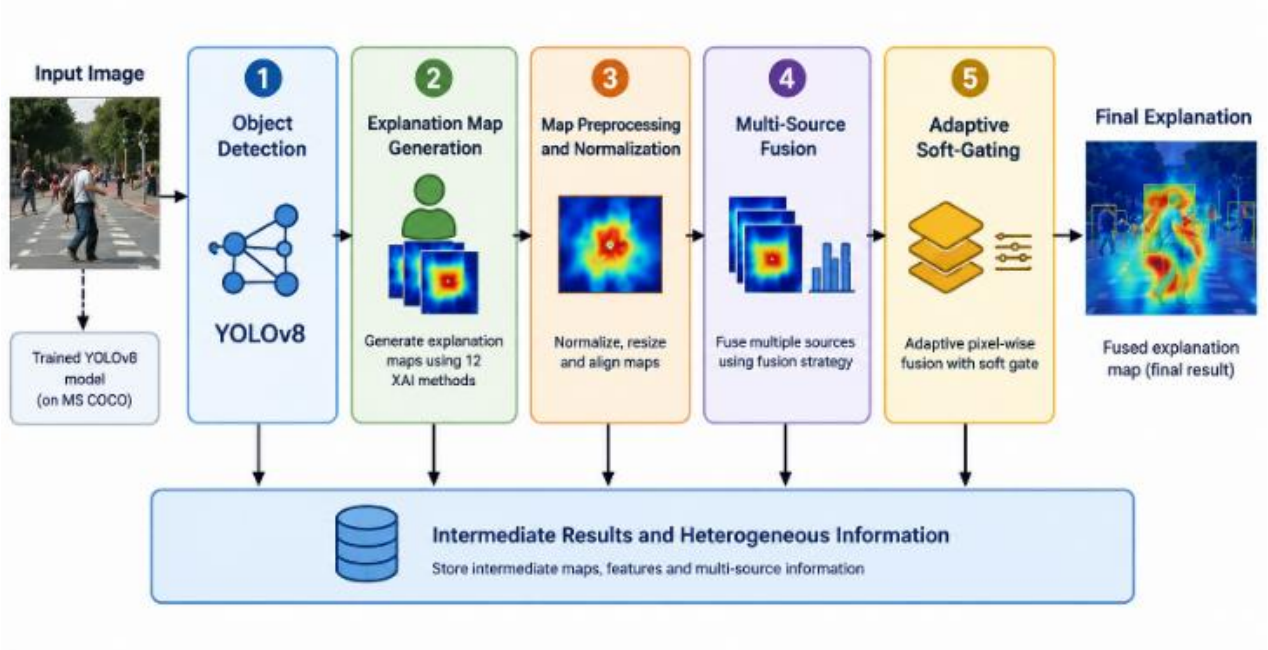

*Figure 4: Overall architecture of the proposed multi-source explainability framework for YOLOv8, illustrating the end-to-end pipeline from instance-level object detection and 12-method attribution generation to statistical normalization and spatially adaptive soft-gated fusion.*

**Stage 1: Object Detection and Target Instance Selection.** Given an input image $I \in \mathbb{R}^{H \times W \times 3}$, the pretrained YOLOv8 detector executes a forward pass to produce a set of $N$ candidate object detections:

$$D = \{(B_i, c_i, s_i)\}_{i=1}^{N}$$

where $B_i$ denotes the spatial bounding-box coordinates, $c_i$ is the predicted class label, and $s_i \in [0,1]$ represents the detection confidence score for the $i$-th instance. Unlike image classification, where a single global label is explained, multi-object scenes require instance-specific attribution to prevent cross-object saliency interference. Consequently, a target selection module filters the detection set to isolate valid instances belonging to the target category of interest (e.g., $T = \{B_i \mid c_i = \text{person}, s_i \geq \tau_{\text{conf}}\}$). Each target instance in $T$ subsequently serves as an independent anchor for explanation generation and instance-level evaluation.

**Stage 2: Multi-Paradigm Explanation Map Generation.** In the second stage, each target detection is analyzed across twelve post-hoc explainability methods spanning three fundamental XAI families (Figure 5):

- **Gradient- and Activation-Based Methods:** Grad-CAM, Grad-CAM++, FullGrad-CAM, FullGrad-CAM++, and Eigen-CAM.
- **Perturbation- and Sampling-Based Methods:** LIME, RISE, D-RISE, and DMFPP.
- **Relevance Propagation Methods:** LRP, CRP, and L-CRP.

Furthermore, to overcome single-detection gradient dilution and inhibitory background noise in complex multi-object scenes, we develop and integrate structurally refined versions of **FullGrad-CAM++** (Section 3.3) and **L-CRP** (Section 3.4). For each target instance, every method outputs a two-dimensional spatial attribution map $M_k \in \mathbb{R}^{H \times W}$, where pixel intensities quantify the estimated contribution of spatial locations to the specific detection outcome.

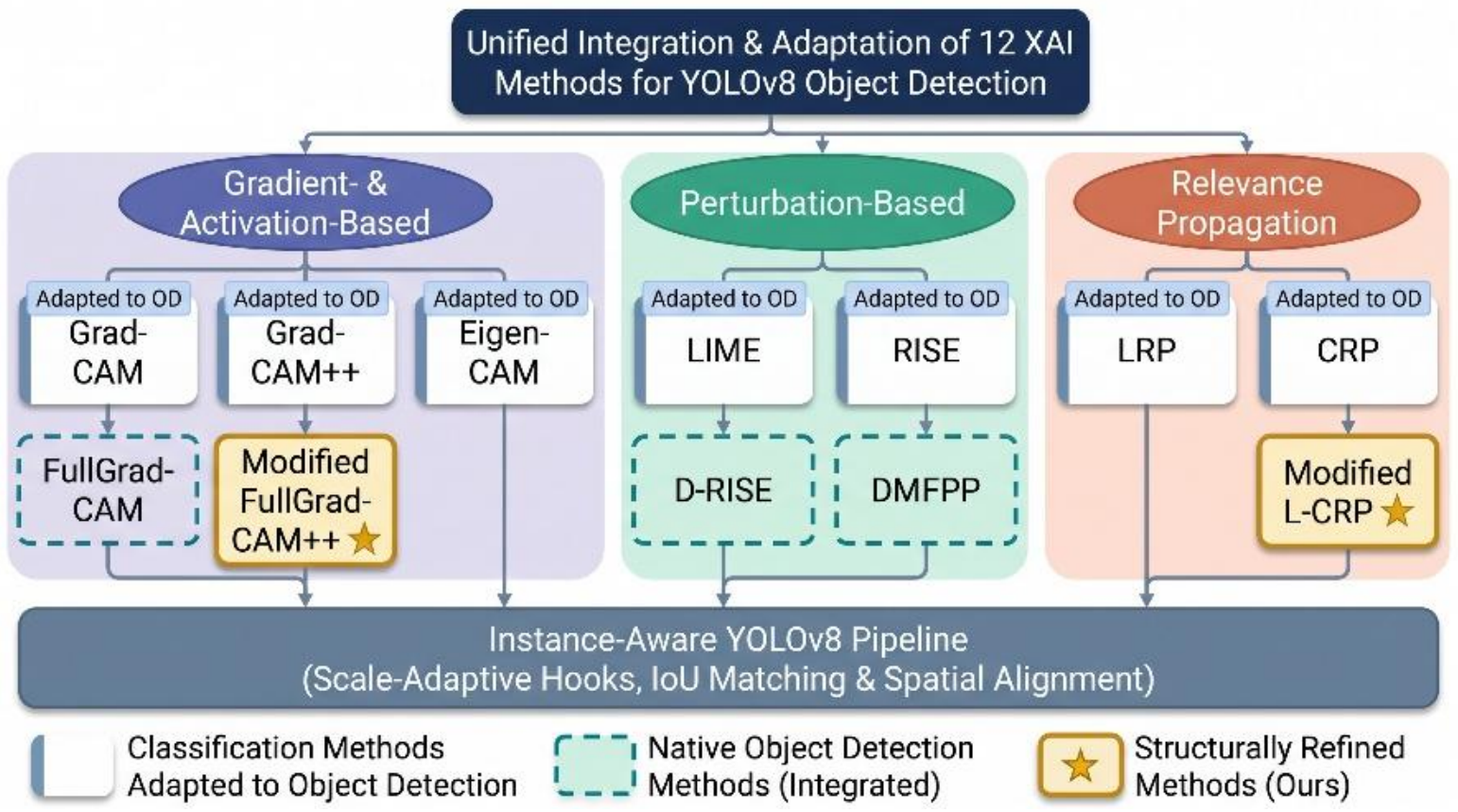

*Figure 5: Unified integration and adaptation of twelve post-hoc XAI methods within the proposed instance-aware YOLOv8 pipeline. The diagram categorizes the methods across three paradigms—gradient- and activation-based, perturbation-based, and relevance propagation—distinguishing between classification-oriented methods adapted to object detection (Adapted to OD), native object detection explainers integrated into the framework, and our structurally refined algorithms (Modified FullGrad-CAM++ and Modified L-CRP).*

**Stage 3: Spatial Alignment and Statistical Normalization.** Because the generated attribution maps originate from disparate computational mechanisms, they exhibit pronounced statistical heterogeneity in numerical scale, dynamic range, skewness, and sparsity. Directly aggregating unnormalized maps causes high-magnitude or spatially diffuse sources to overwhelm compact, sparse attributions. Therefore, each raw map $M_k$ is spatially aligned to the original image dimensions and transformed via a normalization operator $\widehat{M}_k = \mathcal{N}(M_k)$ prior to fusion. While multiple statistical scaling techniques (including mean-variance, second-moment, robust IQR, and percentile normalization) are implemented within our toolkit, **power normalization** is emphasized as a primary mechanism to compress extreme activation peaks and amplify mid-range structural evidence without distorting spatial topology.

**Stage 4: Multi-Source Fusion and Adaptive Soft Gating.** Following comprehensive benchmarking of all twelve baseline explainers, three top-performing complementary representatives—**Modified FullGrad-CAM++** (gradient-based), **Modified L-CRP** (relevance-propagation), and **DMFPP** (perturbation-based)—are selected as input sources for the multi-source fusion module (Figure 6). Within this module, we systematically compare static and global baseline ensemble operators—specifically Additive Fusion (Sum), Multiplicative Fusion, Dynamic Quality Weighting (AutoWeighted), and NormEnsemble (Mean, Max, and Min)—against our proposed **Adaptive Soft Gate** mechanism. Rather than applying a uniform global rule across the entire image, the Adaptive Soft Gate computes location-dependent sigmoid gating weights driven by an image-adaptive threshold and dispersion-scaled temperature parameter, dynamically arbitrating between explanation sources at the pixel level.

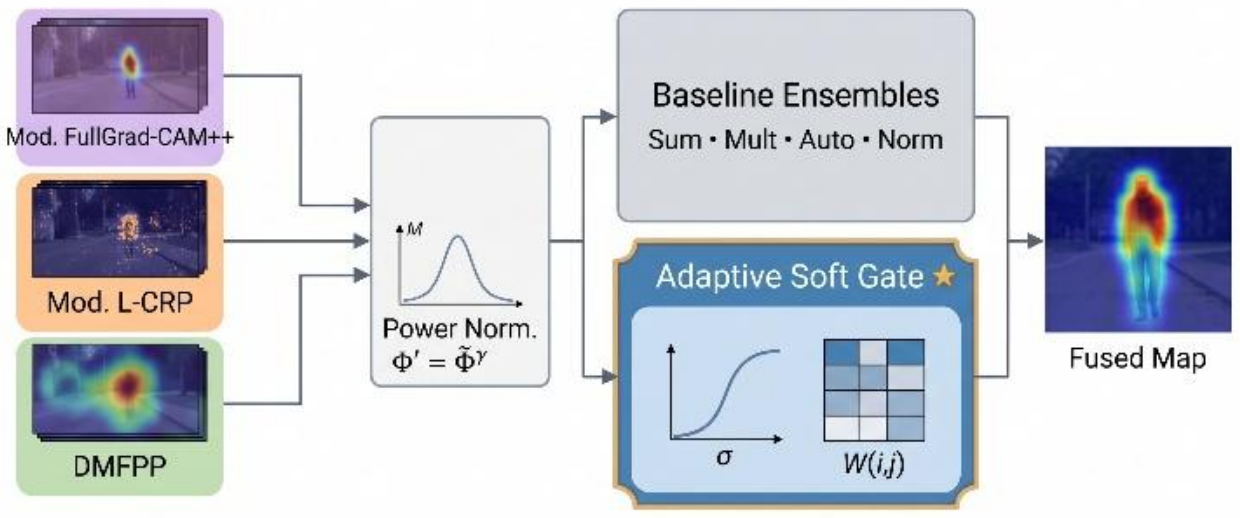

*Figure 6: Overview of the multi-source explanation fusion module. Attribution maps from Modified FullGrad-CAM++, Modified L-CRP, and DMFPP undergo power normalization ($\Phi' = \tilde{\Phi}^{\gamma}$) before being combined via baseline ensemble operators (Sum, Multiplication, AutoWeighted, and NormEnsemble) or the proposed spatially varying Adaptive Soft Gate ($\sigma$, $W(i,j)$) to produce the final fused saliency map.*

**Stage 5: Multi-Criteria Quantitative Evaluation.** Finally, both the individual attribution maps and the fused outputs are evaluated at the per-object and per-image levels using the eight complementary quantitative metrics defined in Section 2.4 (PG, EBPG, Deletion, Insertion, Confidence Drop, d-Deletion, Min-Subset, and d-Min-Subset), supplemented by qualitative heatmap inspection and computational complexity analysis.

## 3.2. Unified Implementation of Explainability Methods in YOLOv8

Applying post-hoc explainability methods to modern object detectors entails fundamental structural challenges that do not arise in standard image classification. In classification networks, the forward pass yields a single probability vector over classes, providing an unambiguous scalar target for gradient backpropagation or output perturbation. In contrast, YOLOv8 features an anchor-free, decoupled multi-head architecture integrated with a Path Aggregation Network and Feature Pyramid Network (PAN-FPN) neck, generating thousands of candidate predictions across multiple spatial scales prior to Non-Maximum Suppression (NMS) (Figure 7). Computing gradients or propagating relevance with respect to the aggregated output tensor mixes attribution signals across multiple co-occurring objects, destroying instance-level separability. To overcome these architectural barriers, all twelve explainability methods were redesigned and integrated into a unified, instance-aware PyTorch execution environment tailored to YOLOv8.

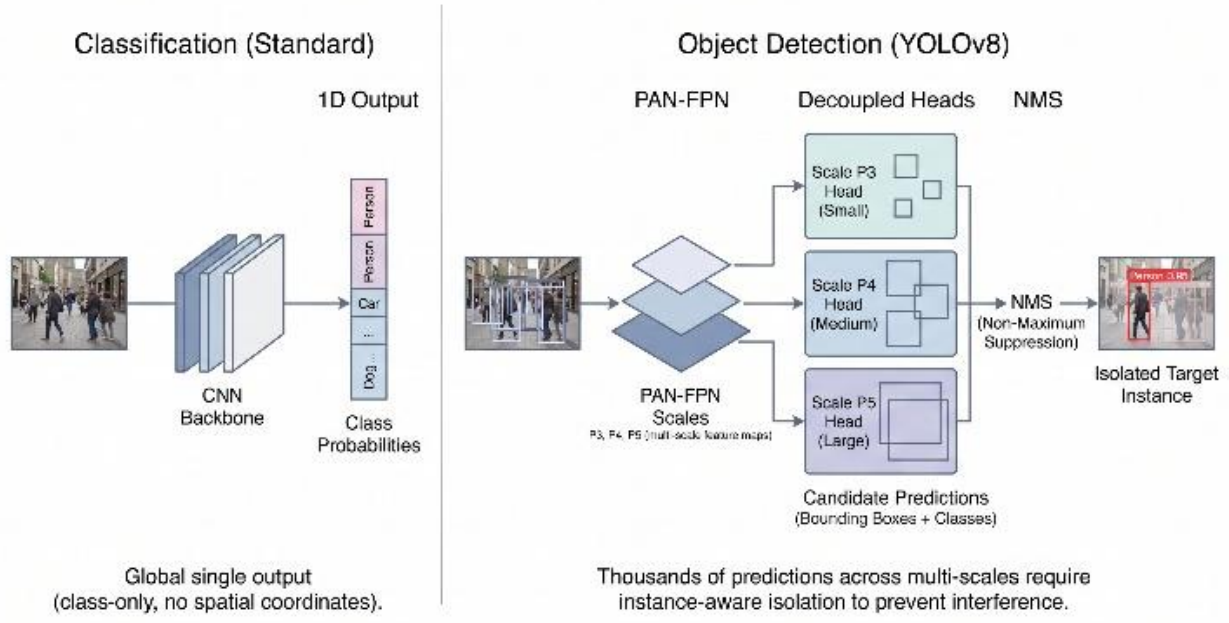

*Figure 7: Structural comparison between standard single-output image classification (left) and multi-scale, multi-branch object detection in YOLOv8 (right). Unlike classification networks that produce a single global class-probability vector, YOLOv8 generates numerous candidate predictions across PAN-FPN feature scales ($P_3, P_4, P_5$) and decoupled detection heads prior to Non-Maximum Suppression (NMS), necessitating instance-aware isolation to prevent cross-object attribution interference.*

### 3.2.1. Definition of the Object-Level Explanation Target

To prevent cross-object attribution leakage in scenes containing multiple instances of the target class, our framework enforces an instance-specific targeting protocol (Figure 8). Rather than explaining class presence globally at the image level, each surviving detection $d_i = (b_i, c_i, s_i)$ after NMS is assigned an independent explanation target.

For internal white-box methods (gradient-based and relevance-propagation techniques), a differentiable instance-specific target scalar $T_i$ is formulated by coupling the detection confidence score $s_i$ with the pre-softmax class logit corresponding to target class $c_i$:

$$T_i = s_i \cdot \text{logit}(c_i)$$

Backpropagation or relevance redistribution is then executed independently with respect to $T_i$ for each detected object.

For black-box perturbation-based methods, masking portions of the input image frequently causes NMS instability—shifting bounding-box coordinates, altering confidence rankings, or suppressing the target instance altogether. Consequently, tracking class probabilities alone across perturbed inputs is unreliable. To maintain consistent instance correspondence across perturbations, we implement an IoU-guided prediction-matching mechanism (Figure 8). For each perturbed input, candidate detections belonging to the target class are scored against the original unperturbed target bounding box $b_{\text{target}}$ via:

$$\text{Score}_j = \text{IoU}\left(b_j, b_{\text{target}}\right) \cdot s_j$$

where the proposal $j$ maximizing $\text{Score}_j$ (or the full composite similarity in D-RISE and DMFPP) is selected as the matched instance representative for that perturbation step.

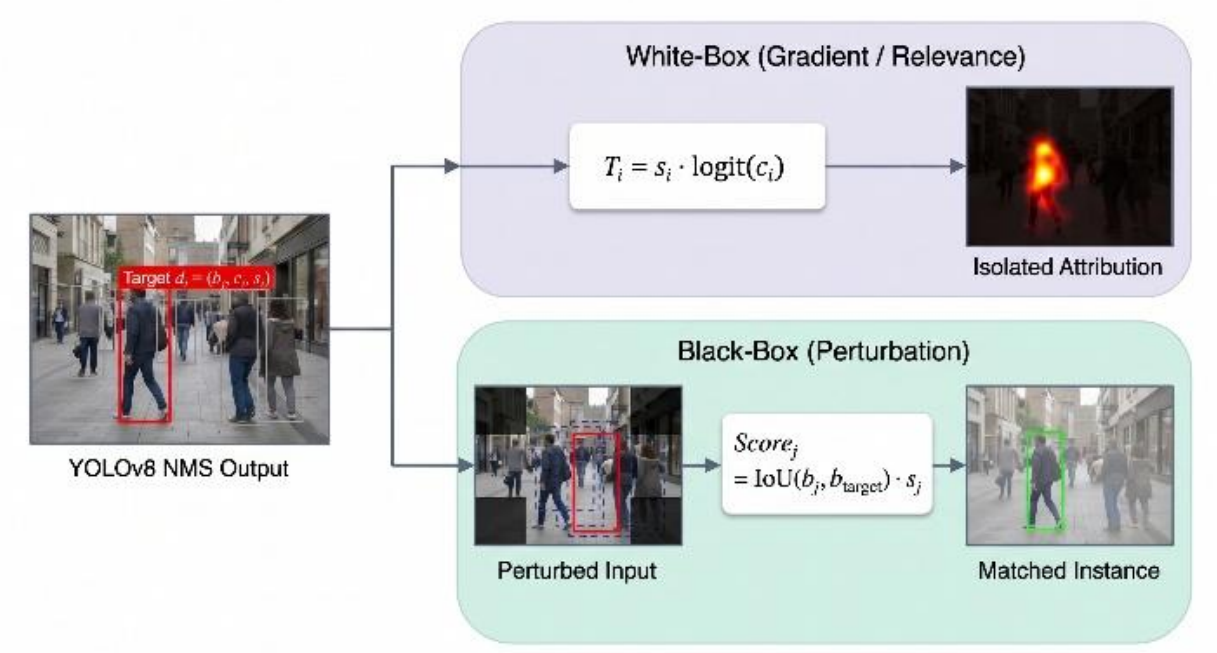

*Figure 8: Instance-level explanation target definition and IoU-based prediction matching in YOLOv8. For each post-NMS target detection $d_i = (b_i, c_i, s_i)$, white-box methods compute isolated attributions via the differentiable target scalar $T_i = s_i \cdot logit(c_i)$ (top), while black-box perturbation methods maintain consistent instance correspondence across masked inputs by maximizing $Score_j = IoU(b_j, b_{target}) \cdot s_j$ (bottom).*

### 3.2.2. Adapting Explainability Paradigms to the YOLOv8 Architecture

Because the three explainability families rely on distinct computational mechanisms, each paradigm is specifically adapted to the internal topology of YOLOv8:

- **Gradient- and Activation-Based Adaptation:** YOLOv8 distributes object predictions across three decoupled detection heads operating at different spatial resolutions: $P_3$ ($80 \times 80$ for small objects), $P_4$ ($40 \times 40$ for medium objects), and $P_5$ ($20 \times 20$ for large objects). Selecting a single fixed convolutional layer for all detections can cause attention dispersion for large objects or complete signal loss for small instances. Therefore, our framework dynamically selects the target feature layer according to the spatial scale of the detected bounding box (Figure 9). In PyTorch, forward_hook and backward_hook functions are registered on the selected neck/head modules to capture intermediate activations and gradients with respect to $T_i$. To eliminate gradient accumulation across co-occurring objects, the computation graph is retained across iterative backward passes while gradients are explicitly zeroed between instances, and spatial attribution is constrained to the target Region of Interest (ROI).
- **Perturbation-Based Adaptation:** To mitigate the high computational cost of repeated forward inference over hundreds of random or morphological masks, input perturbations are executed via vectorized GPU mini-batch processing. Following each batched forward pass through YOLOv8, NMS and IoU-based instance matching are applied in parallel to weight and aggregate the perturbation masks into an instance-specific saliency map.
- **Relevance-Propagation Adaptation:** In multi-head architectures, backward relevance propagation faces branching paths and potential relevance dilution across detection scales. In our implementation, relevance initialization is restricted strictly to the detection head corresponding to the target instance's scale ($P_3$, $P_4$, or $P_5$) and localized to its ROI. Modular propagation rules are applied sequentially across the convolutional and C2f blocks of the YOLOv8 neck and backbone, ensuring that relevance conservation is maintained independently for each object instance before optional multi-instance aggregation.

### 3.2.3. Spatial Alignment and Preprocessing of Explanation Maps

Prior to inference, YOLOv8 applies aspect-ratio-preserving letterbox resizing and padding to map arbitrary input images onto a standardized input resolution (e.g., $640 \times 640$). Accurate quantitative evaluation requires strict coordinate alignment between the ground-truth bounding boxes, predicted detections, and multi-scale saliency maps (Figure 9).

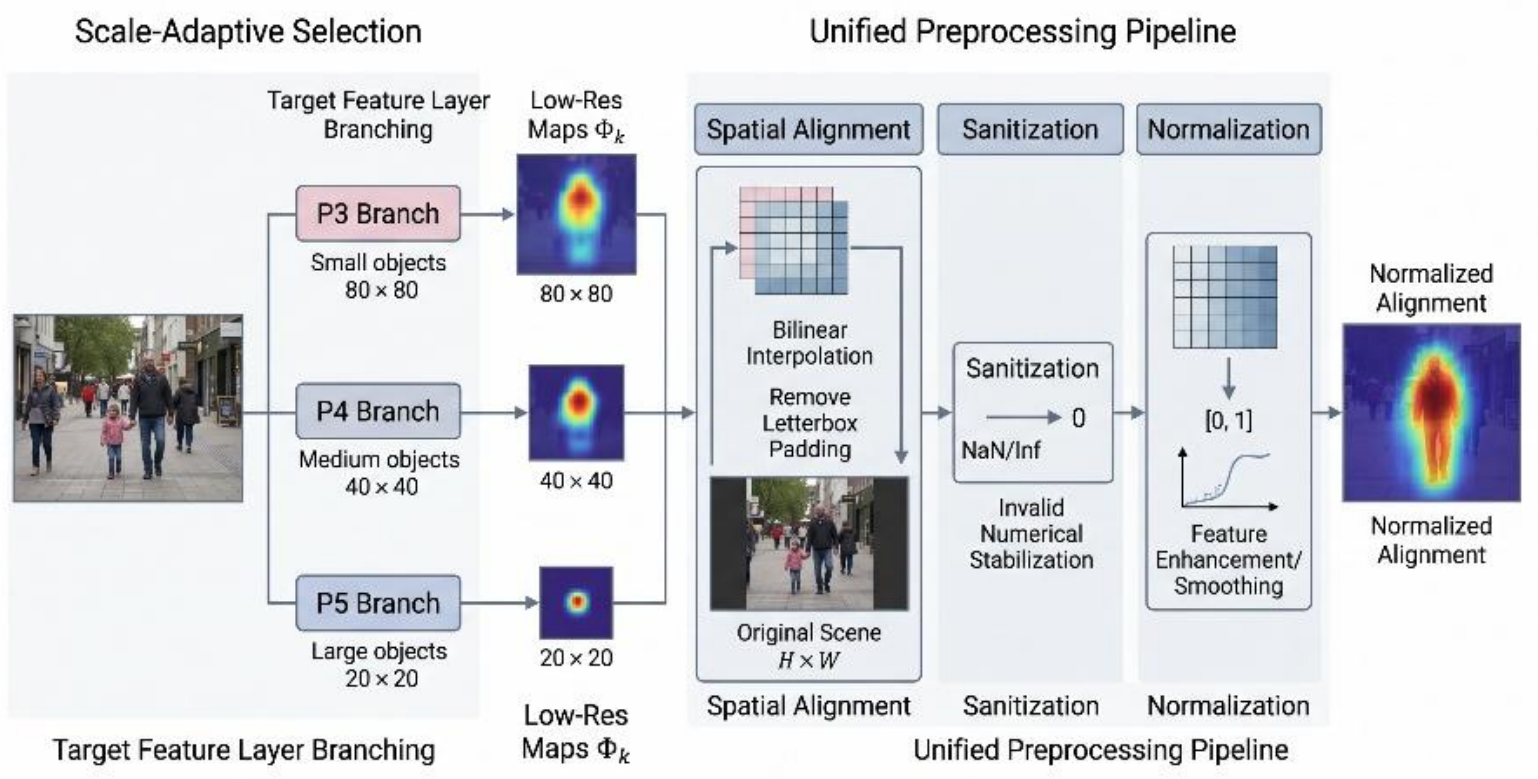

*Figure 9: Scale-adaptive feature layer selection and unified preprocessing pipeline for YOLOv8 explanation maps. Low-resolution attribution maps ($\Phi_k$) extracted from the scale-matched detection branches ($P_3$: $80 \times 80$, $P_4$: $40 \times 40$, and $P_5$: $20 \times 20$) undergo bilinear upsampling, letterbox padding removal to align with the native image coordinates ($H \times W$), numerical sanitization of undefined values (NaN/Inf), and scale normalization prior to evaluation and fusion.*

In our preprocessing pipeline, attribution maps extracted at lower feature resolutions ($80 \times 80$, $40 \times 40$, or $20 \times 20$) are upsampled via bilinear interpolation, cropped to remove letterbox padding, and projected back onto the native coordinate space $(H \times W)$ of the original image. Furthermore, a numerical stabilization filter sanitizes undefined values (NaN/Inf) that can arise from division by near-zero gradients or relevance denominators, followed by scale normalization. This standardized spatial representation ensures fair, bias-free metric computation across all baseline methods and establishes a consistent foundation for our methodological refinements and multi-source fusion.

## 3.3. Modified FullGrad-CAM++

### 3.3.1. Limitations of the Standard Method

FullGrad-CAM++ is a gradient- and activation-map-based explainability method designed to highlight spatial regions that contribute to a model's output. However, in complex object detection scenarios—particularly in images containing multiple instances of the same target category—relying exclusively on a single top-ranked prediction restricts the spatial coverage of the resulting explanation. This limitation is especially pronounced for small, partially occluded, or densely overlapping objects, as the backpropagated gradients associated with a single dominant detection fail to capture the distributed evidence relevant to all co-occurring target instances.

Preliminary empirical analysis within our framework confirmed that depending solely on the highest-confidence prediction leads to incomplete saliency maps that omit secondary instances or under-represent peripheral objects in multi-object scenes. To overcome this structural limitation, we develop a modified version of FullGrad-CAM++. Instead of backpropagating gradients from a single isolated detection score, the proposed modification constructs a weighted multi-instance objective that aggregates evidence from multiple valid detections associated with the target class.

### 3.3.2. Definition of Valid Detections

Let $D_{\text{target}} = \{d_i\}_{i=1}^{N}$ denote the set of model predictions associated with the target class. For each prediction $i$, its relevance and spatial correspondence to a target object $t$ are quantified by combining its spatial overlap and confidence score:

$$m_i = \text{IoU}(b_i, b_t) \cdot (\text{conf}_i)^{\gamma}$$

where $\text{IoU}(b_i, b_t)$ denotes the Intersection over Union between the predicted bounding box $b_i$ and the target object's bounding box $b_t$, $\text{conf}_i$ represents the confidence score of prediction $i$, and $\gamma$ is a hyperparameter governing the influence of confidence. In our implementation, $\gamma = 2$ is selected to penalize low-confidence predictions.

Predictions exhibiting a meaningful degree of spatial and confidence correspondence ($m_i > \tau_{\text{match}}$) are filtered into a subset of valid detections. This filtering step suppresses irrelevant false positives and prevents background noise from corrupting the gradient computation.

### 3.3.3. Adaptive Selection of the Number of Detections

To eliminate dependence on a rigid, hand-tuned number of aggregated instances, the number of detections $k$ utilized for objective construction is determined adaptively based on the cardinality of valid predictions:

$$k = \max\left(1, \left\lfloor \frac{N_{\text{valid}}}{3} \right\rfloor\right)$$

where $N_{\text{valid}}$ denotes the total number of valid detections. Setting $k$ to approximately one-third of the valid detections establishes an optimal balance between reinforcing gradient signals across multiple object instances and suppressing noisy or redundant background proposals.

### 3.3.4. Definition of the Weighted Combined Objective

Once the top $k$ valid predictions are selected, a normalized weight $w_i$ is assigned to each prediction in proportion to its matching score $m_i$:

$$w_i = \frac{m_i}{\sum_{j=1}^{k} m_j}, \quad \sum_{i=1}^{k} w_i = 1$$

The multi-instance combined score for the target class, $y_{mc}$, is subsequently formulated as a weighted linear combination of the target scores $y_i$ of the selected predictions:

$$y_{mc} = \sum_{i=1}^{k} w_i \; y_i$$

This composite objective $y_{mc}$ serves as the root node for gradient backpropagation in the modified FullGrad-CAM++ algorithm. Consequently, the resulting attribution map captures distributed evidence across all relevant target instances rather than depending exclusively on a single top-ranked output.

In summary, while preserving the core convolutional backpropagation structure of FullGrad-CAM++, our modification redefines the explanation target via multi-instance detection aggregation. This design significantly improves the spatial coverage of small and multiple object instances while maintaining robustness against background distraction .

## 3.4. Modified L-CRP

### 3.4.1. Limitations of the Original Method

Local Concept Relevance Propagation (L-CRP) extends concept-conditioned attribution to object detection by initializing backward relevance propagation at individual target bounding boxes [17]. While L-CRP effectively captures object-specific semantic concepts and provides comprehensive spatial coverage of target instances, empirical analysis in complex multi-object scenes reveals a critical limitation: the resulting attribution maps frequently retain negative relevance responses and low-amplitude background activations associated with non-target classes or surrounding context. In the theoretical framework of relevance propagation, negative relevance scores correspond to inhibitory evidence—features that contradict or suppress confidence in the target class prediction. When generating saliency maps intended to isolate positive causal support for a specific detection—or when fusing propagation maps with non-negative gradient attributions—these opposing relevance regions introduce background clutter, degrade spatial focus, and obscure object boundaries.

To overcome this limitation without violating the underlying layer-wise conservation rules during backward propagation, we introduce a CRP-guided post-processing refinement step for L-CRP. The primary objective of this modification is to filter out inhibitory and discordant relevance responses while strictly preserving the positive excitatory evidence supporting the target detection.

### 3.4.2. Map Refinement Based on Non-Negative Relevance

Let $R_{\text{L-CRP}}(x)$ denote the raw relevance score assigned to spatial pixel location $x = (i, j)$ in the instance-level L-CRP attribution map, and let $R_{\text{CRP}}(x)$ represent the corresponding concept-conditioned relevance value obtained from the global CRP map. We formulate a non-negative relevance gating filter that refines the L-CRP output as follows:

$$R_{\text{final}}(x) = \begin{cases} R_{\text{L-CRP}}(x), & \text{if } R_{\text{CRP}}(x) \geq 0 \\ 0, & \text{if } R_{\text{CRP}}(x) < 0 \end{cases}$$

Under this conditioning rule, spatial pixels exhibiting negative (inhibitory) relevance in the CRP map ($R_{\text{CRP}}(x) < 0$) are suppressed to zero, whereas pixels supported by non-negative concept relevance retain their exact instance-level L-CRP attribution magnitudes. By leveraging CRP as a structural mask, this refinement confines spatial relevance strictly to regions that positively align with the learned semantic concepts of the target class.

### 3.4.3. Characteristics of the Proposed Modification

The proposed refinement to L-CRP offers three key methodological advantages in multi-object detection scenarios:

1. **Preservation of Theoretical Propagation Stability:** Because the non-negative filtering is applied as a post-processing mask rather than altering the intermediate redistribution equations, the numerical stability and layer-wise propagation mechanics of L-CRP across the YOLOv8 backbone and neck remain intact.
2. **Suppression of Background Clutter and Non-Target Leakage:** Eliminating discordant negative relevance regions removes low-amplitude contextual noise and cross-class interference, yielding sharper object boundaries and higher spatial compactness.
3. **Statistical Compatibility for Multi-Source Fusion:** By enforcing non-negativity and concentrating relevance energy within true excitatory regions, the refined L-CRP map becomes structurally compatible with non-negative gradient-based (FullGrad-CAM++) and perturbation-based (DMFPP) saliency maps, facilitating seamless statistical normalization and multi-source ensemble fusion.

## 3.5. Multi-Source Fusion of Explanation Maps and the Proposed Adaptive Soft Gate

### 3.5.1. Selection of Explanation Sources

Comprehensive benchmarking of individual explainability methods demonstrates that no single paradigm consistently excels across all evaluation dimensions: gradient-based methods achieve high peak localization but suffer from spatial dispersion, relevance-propagation methods offer compact focus, and perturbation-based techniques capture causal output sensitivity at the expense of smoother boundaries. To harness the complementary strengths of these three distinct paradigms, we select the top-performing representative from each family as input sources for our multi-source fusion framework:

- **Modified FullGrad-CAM++ ($\Phi_e$):** Representing gradient- and activation-based methods, providing strong multi-instance localization and small-object coverage.
- **Modified L-CRP ($\Phi_c$):** Representing backward relevance propagation, offering high spatial compactness, suppressed background clutter, and concept-aligned attribution.
- **DMFPP ($\Phi_d$):** Representing content-aware input perturbation, capturing black-box causal sensitivity and structural object coherence.

### 3.5.2. Alignment and Normalization of Explanation Maps

Attribution maps generated by different paradigms exhibit severe statistical heterogeneity: $\Phi_c$ (modified L-CRP) follows a sparse, heavy-tailed distribution with sharp peaks and extensive zero-valued regions; $\Phi_e$ (modified FullGrad-CAM++) exhibits a continuous, near-Gaussian spatial spread with potential boundary outliers; and $\Phi_d$ (DMFPP) displays a smoother, more uniform distribution accompanied by low-amplitude contextual noise. Directly combining unnormalized maps causes high-magnitude or broadly distributed sources to dominate the fused output.

Prior to fusion, each spatially aligned attribution map $\Phi \in \mathbb{R}^{H \times W}$ is mapped to a standardized unit interval $[0,1]$ via min–max scaling:

$$\widetilde{\Phi}(i,j) = \frac{\Phi(i,j) - \min(\Phi)}{\max(\Phi) - \min(\Phi) + \epsilon}$$

where $\Phi(i,j)$ denotes the raw attribution value at pixel $(i,j)$ and $\epsilon = 10^{-8}$ prevents division by zero. Furthermore, to address distributional skewness across paradigms, our framework incorporates five statistical normalization schemes:

1. **Power Normalization:** Applies a concave power transformation to compress extreme activation peaks and amplify mid-range structural evidence in sparse maps:

$$\Phi'_{i,j} = \left(\widetilde{\Phi}_{i,j}\right)^{\gamma}, \quad \gamma \in (0,1]$$

2. **Mean–Variance Standardization (Z-Score):** Centers and scales distributions using the spatial mean $\mu_\Phi$ and standard deviation $\sigma_\Phi$ ($\Phi'_{i,j} = \left(\Phi_{i,j} - \mu_\Phi\right)/\sigma_\Phi$).
3. **Robust IQR Normalization:** Mitigates extreme boundary outliers using the median and interquartile range ($\Phi'_{i,j} = \left(\Phi_{i,j} - \text{median}(\Phi)\right)/\text{IQR}(\Phi)$, where $\text{IQR} = Q_3 - Q_1$).
4. **Second-Moment Scaling:** Normalizes spatial dispersion without shifting the mean ($\Phi'_{i,j} = \Phi_{i,j}/\sqrt{\frac{1}{HW}\sum_{i,j}\left(\Phi_{i,j} - \overline{\Phi}\right)^2}$).
5. **Percentile Clipping Normalization:** Truncates extreme top and bottom $\alpha\%$ noise percentiles ($P_\alpha, P_{100-\alpha}$) before linear rescaling to $[0,1]$.

As demonstrated in our experimental analysis (Section 4.5.2), **power normalization** provides the most effective cross-paradigm statistical alignment, preventing peak saturation while preserving object boundaries.

### 3.5.3. Baseline Fusion Strategies

To rigorously evaluate the impact of the aggregation operator, four established ensemble strategies (yielding six baseline configurations) are implemented as independent comparative baselines against our proposed method:

- **(a) Additive Fusion (Sum):** Computes the pixel-wise sum across all $K = 3$ normalized sources:

$$\Phi_{\text{sum}}(i,j) = \sum_{k=1}^{K} \Phi'_k(i,j)$$

Additive fusion maximizes feature recall by preserving any region highlighted by at least one source, though it can accumulate background noise.

- **(b) Multiplicative Fusion:** Computes the element-wise product across sources [21]:

$$\Phi_{\text{mult}}(i,j) = \prod_{k=1}^{K} \Phi'_k(i,j)$$

This operator enforces strict consensus, amplifying only spatial regions where all three paradigms simultaneously exhibit high activation while suppressing discordant background noise.

- **(c) NormEnsemble (Mean, Max, Min):** Following the *NormEnsembleXAI* framework [8], normalized maps are aggregated via three statistical pixel-wise operators:

$$\Phi_{\text{mean}}(i,j) = \frac{1}{K}\sum_{k=1}^{K} \Phi'_k(i,j), \quad \Phi_{\text{max}}(i,j) = \max_k \Phi'_k(i,j), \quad \Phi_{\text{min}}(i,j) = \min_k \Phi'_k(i,j)$$

where Mean reduces inter-method variance, Max prioritizes spatial coverage, and Min isolates high-agreement core regions.

- **(d) Dynamic Quality Weighting (AutoWeighted / Auto Sum):** Assigns a global adaptive weight $w_k$ to each explanation source proportional to its intrinsic map quality metric $Q_k$ [8]:

$$\Phi_{\text{weighted}}(i,j) = \sum_{k=1}^{K} w_k \, \Phi'_k(i,j), \quad w_k = \frac{Q_k}{\sum_{m=1}^{K} Q_m}, \quad \sum_{k=1}^{K} w_k = 1$$

where map quality $Q_k$ is quantified using spatial concentration and stability indicators, including spatial entropy ($H_k = -\sum p_i \log p_i$, favoring lower entropy/higher focus), foreground-to-background Signal-to-Noise Ratio ($\text{SNR}_k = \mu_{\text{fg}}/\sigma_{\text{bg}}$), and perturbation stability ($1 - \text{var}\left(\Phi_k^{\text{pert}}\right)$).

### 3.5.4. Core Concept of Adaptive Soft Gate

A fundamental limitation of the baseline ensemble strategies above is that they apply a uniform combination rule or a single global weight $w_k$ across every pixel in the image. However, in multi-object scenes, the reliability of an explanation paradigm varies locally from pixel to pixel. To resolve this spatial heterogeneity, we propose the **Adaptive Soft Gate**, a data-driven, pixel-wise fusion mechanism that dynamically modulates the contribution of each explanation source across spatial coordinates $(i,j)$ (Figure 10).

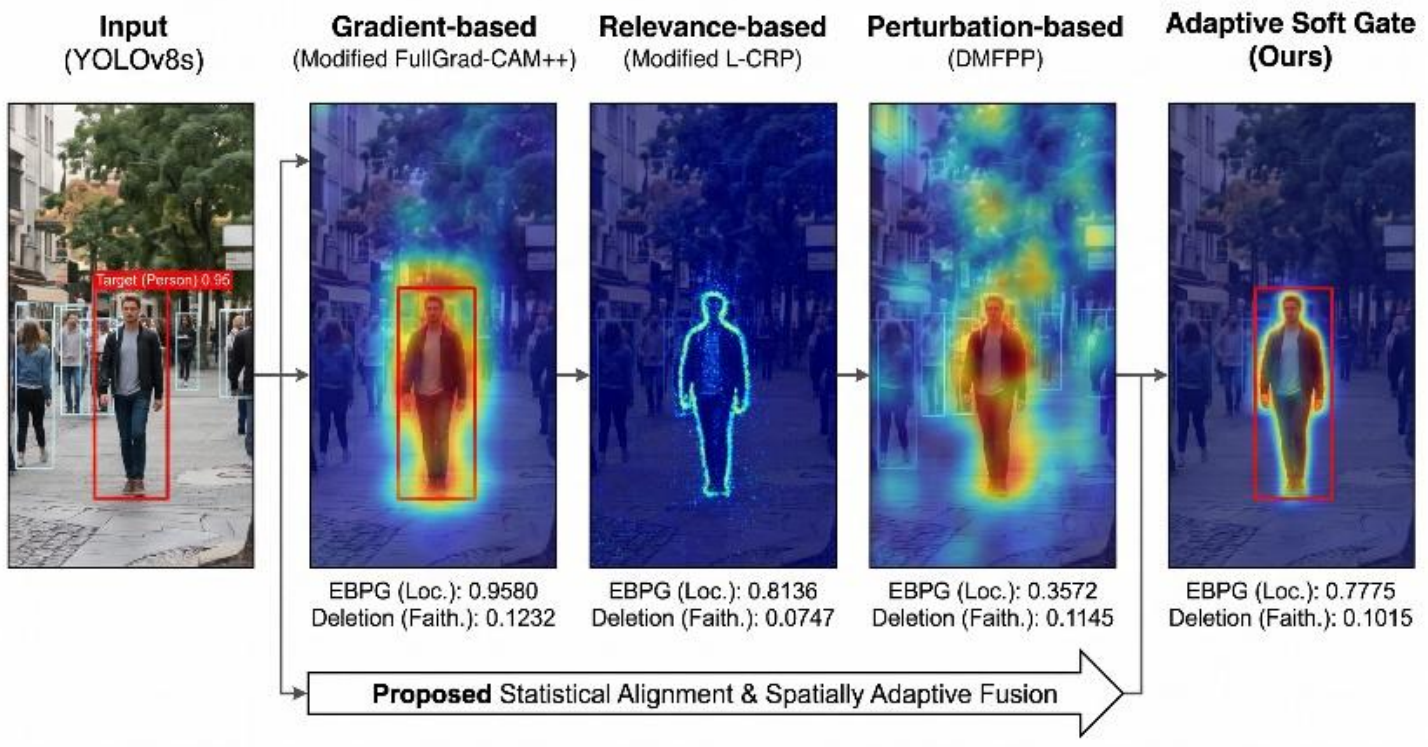

*Figure 10: Qualitative and quantitative comparison of complementary explanation paradigms on a multi-object YOLOv8s detection scene. While individual explainers exhibit a clear trade-off between spatial localization (EBPG) and causal faithfulness (Deletion)—ranging from concentrated gradient maps (Modified FullGrad-CAM++) and sparse relevance attributions (Modified L-CRP) to diffuse perturbation heatmaps (DMFPP)—the proposed **Adaptive Soft Gate** fusion achieves a sharper, background-suppressed explanation with a balanced multi-criteria profile (EBPG: 0.7775, Deletion: 0.1015).*

In its foundational two-source formulation—combining a continuous gradient-based map $\Phi_e$ and a compact causal/propagation map $\Phi_c$—the soft-gated attribution $\Phi_{\text{soft}}(i,j)$ is defined as:

$$\Phi_{\text{soft}}(i,j) = G(i,j)\,\Phi_e(i,j) + \lambda\,\Phi_c(i,j)$$

where $G(i,j) \in [0,1]$ denotes the spatially varying soft-gating weight at pixel $(i,j)$, and $\lambda = 0.1$ is a stabilization coefficient that preserves baseline causal evidence and prevents complete suppression of sparse attributions.

The pixel-wise gating function $G(i,j)$ is parameterized via a continuous sigmoid activation function (Figure 11):

$$G(i,j) = \frac{1}{1 + \exp\left(-\frac{\Phi_{\text{ref}}(i,j) - \tau}{T}\right)}$$

where $\Phi_{\text{ref}}$ denotes the reference attribution map guiding the gate, $\tau$ is an image-adaptive activation threshold, and $T$ is a temperature parameter governing transition smoothness. Unlike hard binary thresholding, the sigmoid gate ensures smooth spatial transitions between explanation paradigms across object boundaries.

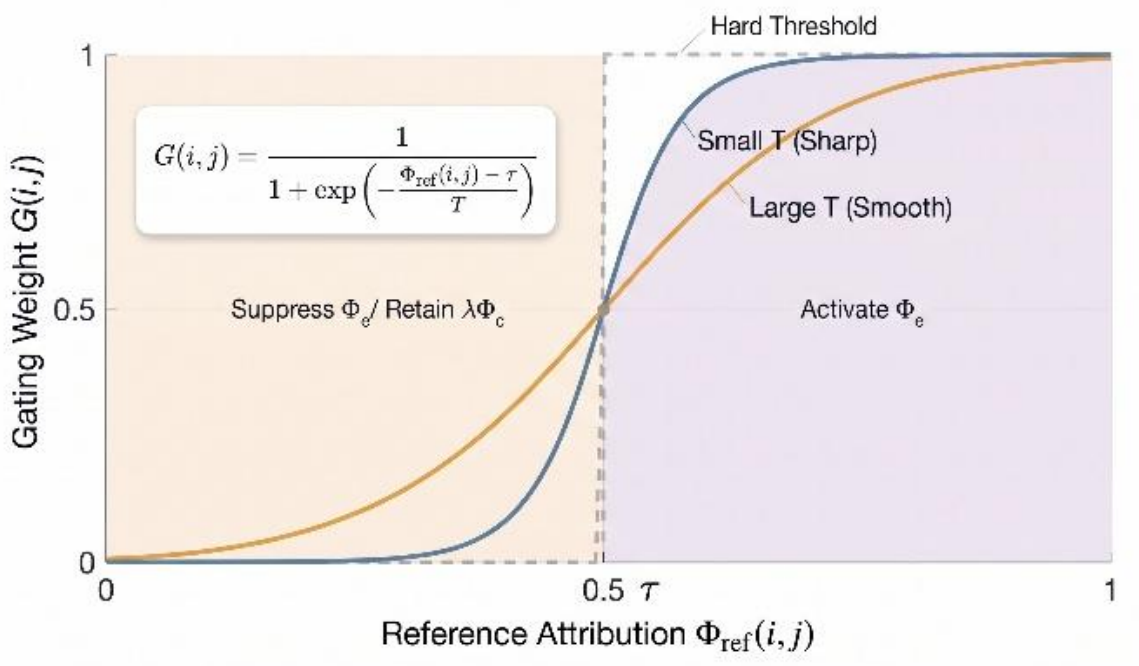

*Figure 11: Mathematical formulation and response behavior of the sigmoid gating function $G(i,j)$. Compared to discontinuous hard thresholding at $\tau$, the temperature parameter $T$ controls transition smoothness—shifting smoothly from suppressing $\Phi_e$ (retaining $\lambda\Phi_c$) below $\tau$ to activating $\Phi_e$ above $\tau$.*

### 3.5.5. Adaptive Determination of Threshold ($\tau$) and Temperature ($T$)

Rather than relying on fixed, manually tuned hyperparameters across all images, both the gating threshold $\tau$ and temperature $T$ are computed adaptively from the statistical distribution of each individual image (Figure 12).

First, the adaptive threshold $\tau$ is determined via binary search such that the spatial mean of the gating map across the $H \times W$ image converges to a target activation ratio $\alpha$:

$$\frac{1}{HW}\sum_{i=1}^{H}\sum_{j=1}^{W} G(i,j) \approx \alpha$$

where $\alpha \in [0.35,0.40]$ is selected to ensure that an optimal proportion of foreground pixels remains within the active transition zone of the gate, automatically adapting to scene density and object scale.

Second, the temperature parameter $T$ is scaled proportionally to the spatial dispersion (standard deviation $\sigma_{\text{ref}}$) of the reference map:

$$T = \gamma\,\sigma_{\text{ref}}$$

where $\gamma \in [0.7,0.8]$ is a scaling constant. This formulation ensures that highly concentrated maps (small $\sigma_{\text{ref}}$) induce sharper spatial transitions around compact objects, whereas broadly distributed maps (large $\sigma_{\text{ref}}$) yield gentler gating transitions that prevent artificial fragmentation.

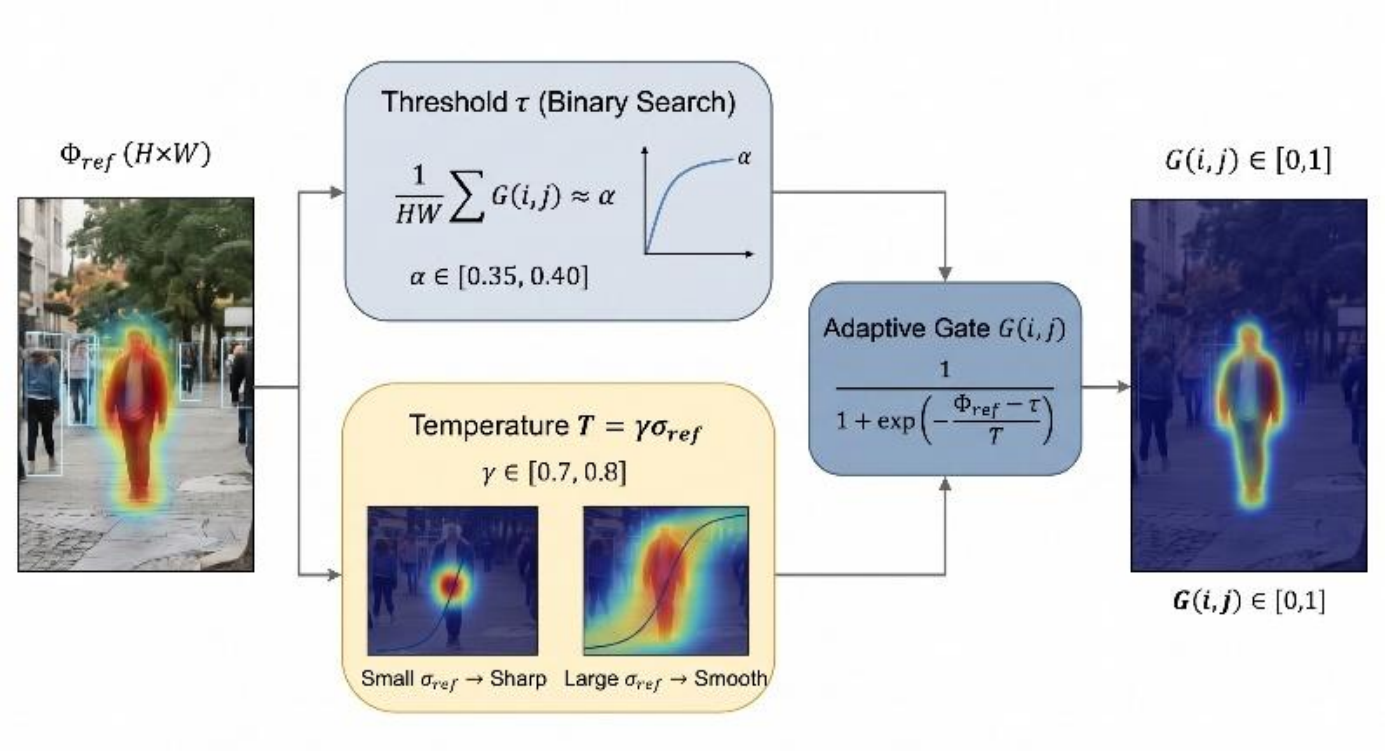

*Figure 12: Data-driven determination of the adaptive threshold $\tau$ via binary search and dispersion-based scaling of the temperature parameter $T = \gamma\sigma_{ref}$ ($\gamma \in [0.7,0.8]$) so that the spatial mean of $G(i,j)$ converges to a target activation ratio $\alpha \in [0.35,0.40]$ within the Adaptive Soft Gate framework.*

### 3.5.6. Extension to Three-Source Cyclic Soft Gating

To integrate all three complementary paradigms—modified FullGrad-CAM++ ($\Phi_e$), modified L-CRP ($\Phi_c$), and DMFPP ($\Phi_d$)—we extend the Adaptive Soft Gate into a cyclic three-source architecture (Figure 13). First, three pairwise soft-gated fusion maps ($\Phi_{ce}, \Phi_{ed}, \Phi_{dc}$) are constructed using independent sigmoid gates $G_{ce}, G_{ed}$, and $G_{dc}$:

$$\Phi_{ce} = G_{ce}\Phi_e + (1 - G_{ce})\Phi_c$$

$$\Phi_{ed} = G_{ed}\Phi_d + (1 - G_{ed})\Phi_e$$

$$\Phi_{dc} = G_{dc}\Phi_c + (1 - G_{dc})\Phi_d$$

where each gate locally arbitrates between its respective pair of explanation paradigms.

Next, to prevent noisy or overly diffuse pairwise combinations from degrading the final attribution, we compute the spatial standard deviation $\sigma_k$ for each pairwise map $k \in \{ce, ed, dc\}$ and assign inverse-dispersion weights $w_k$:

$$w_k = \frac{1/\sigma_k}{\sum_{m \in \{ce,ed,dc\}} (1/\sigma_m)}, \quad \sum_k w_k = 1$$

This inverse-dispersion weighting prioritizes spatially coherent, compact pairwise maps over diffuse ones. Finally, the three-source Adaptive Soft Gate explanation $\Phi_{\text{soft}}$ is obtained by aggregating the weighted pairwise maps alongside a global stabilization term ($\lambda = 0.1$):

$$\Phi_{\text{soft}} = w_1\Phi_{ce} + w_2\Phi_{ed} + w_3\Phi_{dc} + \lambda\left(\frac{\Phi_c + \Phi_e + \Phi_d}{3}\right)$$

As shown in Figure 13, this hierarchical architecture operates across three levels of adaptation: (1) pixel-level local arbitration via sigmoid soft gates, (2) image-level statistical calibration via $\tau$ and $T$, and (3) ensemble-level dispersion weighting via $w_k$, complemented by mean-source stabilization.

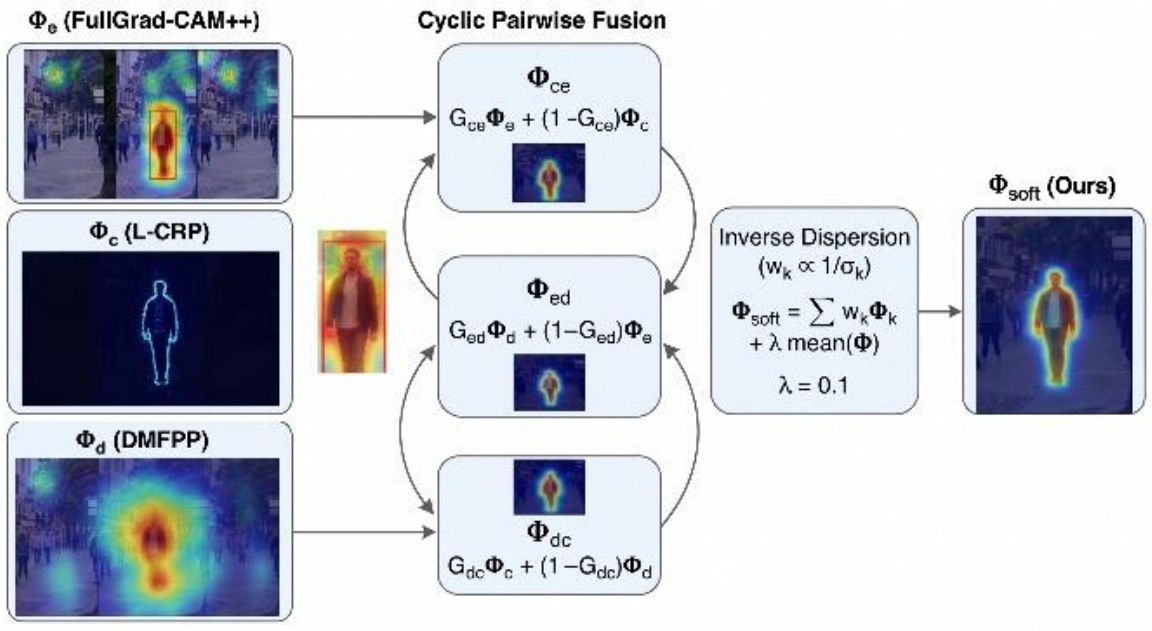

*Figure 13: Extension of the Adaptive Soft Gate to three complementary explanation sources ($\Phi_e$, $\Phi_c$, and $\Phi_d$). Cyclic pairwise soft-gated maps ($\Phi_{ce}$, $\Phi_{ed}$, and $\Phi_{dc}$) are combined via inverse-dispersion weighting ($w_k \propto 1/\sigma_k$) and mean-source stabilization ($\lambda = 0.1$) to produce a sharper, background-suppressed fused explanation $\Phi_{soft}$.*

## 3.6. Multi-Criteria Quantitative Evaluation Protocol

To evaluate all twelve baseline methods, the two refined algorithms, and the seven multi-source fusion strategies without bias toward any single interpretability dimension, we apply the eight quantitative metrics defined in Section 2.4 (PG, EBPG, Deletion, Insertion, Confidence Drop, d-Deletion, Min-Subset, and d-Min-Subset). Crucially, all metrics are computed at two distinct levels of granularity:

- **Per-Object Evaluation:** Each detected target instance is evaluated independently against its corresponding instance-level saliency map and ground-truth bounding box, capturing method performance under multi-instance occlusion and scale variation.
- **Per-Image Evaluation:** Instance-level scores are aggregated across each scene to characterize global image-level explanation behavior.

Furthermore, in detection-aware perturbation metrics (d-Deletion and d-Min-Subset), only valid predictions maintaining positive spatial overlap ($\text{IoU} > 0$) with the target instance are tracked across perturbation steps. This dual-level, eight-metric protocol provides a rigorous foundation for analyzing the localization–faithfulness trade-off in Section 4.

# 4. Experimental Setup and Results

## 4.1. Experimental Setup

The experimental evaluation is designed to systematically benchmark post-hoc explainability methods on the YOLOv8 object detector and to quantify the impact of our algorithmic refinements and multi-source adaptive fusion on explanation quality. The experiments are structured into three progressive stages:

1. **Baseline Benchmarking:** Twelve post-hoc explainability methods spanning gradient/activation-based, perturbation-based, and relevance-propagation families are evaluated across eight quantitative metrics at both the per-image and per-object levels.

2. **Methodological Refinements:** The proposed multi-detection **Modified FullGrad-CAM++** and CRP-guided **Modified L-CRP** algorithms are evaluated against their standard counterparts to verify improvements in spatial concentration, small-object coverage, and causal faithfulness.
3. **Multi-Source Normalization and Fusion:** Combining the three selected paradigm representatives (Modified FullGrad-CAM++, Modified L-CRP, and DMFPP), we evaluate the proposed **Adaptive Soft Gate** against six baseline ensemble configurations under both unnormalized and power-normalized settings, followed by a computational complexity analysis.

## 4.2. Dataset and Curated Multi-Instance Benchmark

Experiments were conducted using the MS COCO 2017 benchmark dataset[23], which features complex everyday scenes with diverse object scales, lighting variations, and background clutter. To rigorously evaluate instance-level separability without confounding inter-class variance, our quantitative evaluation focuses on the *person* category—the most frequent and structurally diverse class in MS COCO, characterized by articulated poses, heavy crowd occlusion, and extreme scale variations.

Given the substantial computational cost of perturbation-based explainers (requiring hundreds of forward passes per image) and instance-level perturbation metrics (Deletion, Insertion, d-Deletion, Min-Subset, and d-Min-Subset), a controlled benchmark of 100 multi-object test images was curated from MS COCO 2017. Crucially, every selected image contains multiple co-occurring instances of the *person* class, purposefully sampled across varying crowd densities, object scales (small distant pedestrians to large foreground subjects), partial occlusions, and complex backgrounds. Evaluating all metrics at both the **per-image** and **per-object** levels ensures that an explanation method is tested not merely on global scene saliency, but on its ability to isolate evidence for individual instances.

### 4.2.1. Baseline Detector and Inference Settings

The pretrained YOLOv8s model (trained on MS COCO 2017) was employed as the fixed baseline object detector. During inference, the detection confidence threshold was set to $\tau_{\text{conf}} = 0.25$ and the Non-Maximum Suppression IoU threshold was fixed at $\tau_{\text{NMS}} = 0.45$, retaining standard architectural hyperparameters. Keeping the detector weights and inference thresholds strictly fixed ensures that all observed variations in attribution quality stem solely from the explainability mechanisms and fusion strategies.

### 4.2.2. Computational Environment and Runtime Analysis

All experiments were executed on a workstation equipped with an NVIDIA GeForce RTX 4060 Ti GPU (16 GB dedicated VRAM) and 32 GB of DDR5 system memory. The software environment was implemented in Python using PyTorch (v1.9.0) and the Ultralytics YOLOv8 framework (v8.0.0), alongside OpenCV, SciPy, NumPy, scikit-image, and pycocotools for metric computation.

Table 1 summarizes the end-to-end execution times required by each methodological family to generate instance-level saliency maps across the 100 multi-object images.

Gradient-based and backward relevance-propagation methods are computationally efficient, requiring 15–20 minutes for the entire benchmark. Crucially, our proposed refinements (**Modified FullGrad-CAM++** and **Modified L-CRP**) require approximately 18 minutes, introducing negligible overhead compared to their standard counterparts. Conversely, input perturbation-based methods (LIME, RISE, D-RISE, and DMFPP) require 34–50 minutes due to repeated forward passes over hundreds of masked inputs.

*Table 1: Approximate computational runtime for generating instance-level explanations across 100 multi-object MS COCO images on an NVIDIA RTX 4060 Ti GPU.*

| **Explainability Method(s)** | **Methodological Paradigm** | **Approx. Runtime (100 Images)** |
| --- | --- | --- |
| Grad-CAM, Grad-CAM++, FullGrad-CAM, Eigen-CAM, LRP, CRP | Gradient / Activation / Relevance Propagation | 15–20 min |
| **Modified FullGrad-CAM++ (Ours)** | Multi-Detection Gradient Attribution | **18 min** |
| **Modified L-CRP (Ours)** | CRP-Refined Relevance Propagation | **18 min** |
| DMFPP | Morphological Fragmental Perturbation | 34 min |
| LIME, RISE, D-RISE | Random Mask / Superpixel Perturbation | 40–50 min |

## 4.3. Evaluation of Baseline and Refined Explainability Methods

In the first experimental stage, all twelve baseline explainability methods—spanning gradient/activation-based (Grad-CAM, Grad-CAM++, FullGrad-CAM, FullGrad-CAM++, Eigen-CAM), perturbation-based (LIME, RISE, D-RISE, DMFPP), and relevance-propagation (LRP, CRP, L-CRP) paradigms—were evaluated on the multi-object benchmark. Figure 14 illustrates representative qualitative saliency maps across all twelve methods for a multi-person scene, while Tables 2, 3, and 4 report the corresponding quantitative results0 at the per-image and per-object levels.

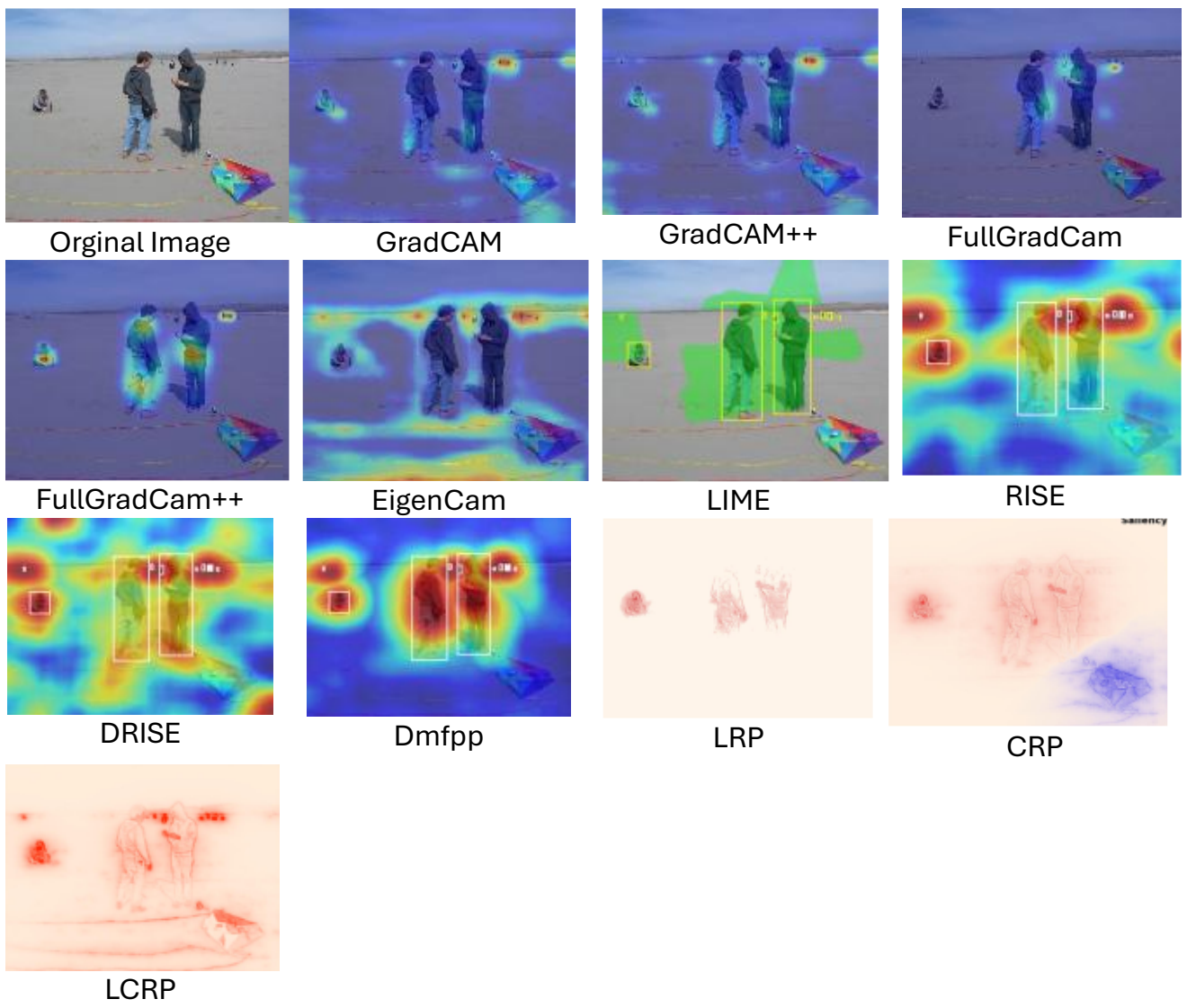

*Figure 14: Qualitative comparison of instance-level saliency maps generated by the twelve baseline explainability methods across a multi-object scene from the person class.*

*Table 2: Quantitative comparison of gradient- and activation-based explainability methods at the per-image and per-object levels. Best values per metric are highlighted in **bold**.*

| Metric | Grad-CAM (Img / Obj) | Grad-CAM++ (Img / Obj) | FullGrad-CAM (Img / Obj) | FullGrad-CAM++ (Img / Obj) | Eigen-CAM (Img / Obj) |
|---|---|---|---|---|---|
| **PG (↑)** | 0.9988 / 0.9950 | 0.9988 / 0.9950 | **1.0000 / 1.0000** | 0.9988 / 0.9950 | 0.9938 / 0.9925 |
| **EBPG (↑)** | **0.9879 / 0.9874** | 0.9840 / 0.9849 | 0.9282 / 0.9078 | 0.9331 / 0.9153 | 0.9739 / 0.9724 |
| **Deletion (↓)** | 0.1413 / 0.1029 | 0.1365 / **0.1024** | 0.1477 / 0.1328 | **0.1324** / 0.1163 | 0.1721 / 0.1391 |
| **Insertion (↑)** | 0.5660 / 0.5712 | 0.5784 / **0.5769** | 0.5592 / 0.5337 | **0.6046** / 0.5746 | 0.5383 / 0.5181 |
| **Confidence Drop (↓)** | 0.4094 / 0.4604 | 0.4155 / 0.4749 | 0.4125 / 0.4802 | 0.4735 / 0.5057 | **0.3750 / 0.4500** |
| **d-Deletion (↓)** | 0.3695 / 0.3430 | 0.3691 / 0.3462 | 0.3756 / 0.3720 | **0.3380 / 0.3424** | 0.3926 / 0.3857 |
| **Min-Subset (↓)** | 0.5397 / 0.7130 | 0.5305 / 0.7130 | **0.5052 / 0.6887** | 0.5193 / 0.7047 | 0.5377 / 0.7115 |
| **d-Min-Subset (↓)** | 0.2145 / 0.2153 | 0.2041 / **0.2119** | **0.1847** / 0.2122 | 0.1935 / 0.2205 | 0.2320 / 0.2408 |
| **Mean** | 0.6970 / 0.6733 | 0.6948 / 0.6718 | 0.6697 / 0.6552 | 0.6807 / 0.6632 | 0.6826 / 0.6670 |
| **Variance** | 0.0610 / 0.0610 | 0.0622 / 0.0617 | 0.0571 / 0.0614 | 0.0567 / 0.0613 | 0.0568 / 0.0571 |
| **Std. Dev.** | 0.2469 / 0.2469 | 0.2495 / 0.2483 | 0.2391 / 0.2477 | 0.2382 / 0.2477 | 0.2384 / 0.2390 |

*Table 3: Quantitative comparison of perturbation-based explainability methods at the per-image and per-object levels.*

| Metric | LIME (Img / Obj) | RISE (Img / Obj) | D-RISE (Img / Obj) | DMFPP (Img / Obj) |
|---|---|---|---|---|
| **PG (↑)** | **0.9981 / 0.9925** | 0.4626 / 0.2687 | 0.4362 / 0.2537 | 0.5228 / 0.2886 |
| **EBPG (↑)** | **0.7858 / 0.8021** | 0.2822 / 0.1586 | 0.2923 / 0.1639 | 0.3572 / 0.1986 |
| **Deletion (↓)** | 0.1302 / 0.1357 | 0.1418 / 0.1231 | **0.1145** / 0.1068 | **0.1145 / 0.1064** |
| **Insertion (↑)** | 0.5732 / 0.5190 | 0.5905 / 0.5594 | 0.6067 / 0.5726 | **0.6344 / 0.5861** |
| **Confidence Drop (↓)** | **0.1904 / 0.2486** | 0.3829 / 0.4397 | 0.3371 / 0.4231 | 0.3621 / 0.4155 |
| **d-Deletion (↓)** | **0.3355** / 0.3746 | 0.3788 / 0.3679 | 0.3704 / 0.3646 | 0.3843 / **0.3625** |
| **Min-Subset (↓)** | 0.4846 / 0.6729 | 0.2529 / 0.3145 | 0.2887 / 0.3647 | **0.2199 / 0.2552** |
| **d-Min-Subset (↓)** | 0.1568 / 0.2015 | 0.1597 / 0.1586 | 0.1579 / 0.1579 | **0.1366 / 0.1307** |
| **Mean** | 0.7575 / 0.7100 | 0.6274 / 0.5729 | 0.6333 / 0.5716 | 0.6621 / 0.6004 |
| **Variance** | 0.0228 / 0.0390 | 0.0326 / 0.0557 | 0.0338 / 0.0565 | 0.0275 / 0.0550 |
| **Std. Dev.** | 0.1511 / 0.1975 | 0.1805 / 0.2359 | 0.1837 / 0.2377 | 0.1659 / 0.2344 |

*Table 4: Quantitative comparison of relevance-propagation explainability methods at the per-image and per-object levels.*

| **Metric** | **LRP (Img / Obj)** | **CRP (Img / Obj)** | **L-CRP (Img / Obj)** |
|---|---|---|---|
| **PG (↑)** | 0.9960 / 0.9900 | **0.9990 / 0.9975** | 0.9683 / 0.9602 |
| **EBPG (↑)** | 0.7642 / 0.6041 | **0.8531 / 0.7468** | 0.7475 / 0.5804 |
| **Deletion (↓)** | 0.0776 / 0.0629 | 0.0775 / 0.0627 | **0.0772 / 0.0608** |
| **Insertion (↑)** | **0.6462 / 0.6255** | 0.6429 / 0.6220 | 0.6383 / 0.6173 |
| **Confidence Drop (↓)** | 0.1470 / 0.2258 | 0.1410 / 0.2196 | **0.1383 / 0.2135** |
| **d-Deletion (↓)** | 0.3152 / 0.2591 | 0.2545 / 0.2252 | **0.2296 / 0.2119** |
| **Min-Subset (↓)** | 0.2213 / **0.2419** | **0.2211** / 0.2564 | 0.2462 / 0.2973 |
| **d-Min-Subset (↓)** | 0.1284 / 0.1076 | **0.1210 / 0.1026** | 0.1267 / 0.1181 |
| **Mean** | 0.8146 / 0.7903 | 0.8350 / 0.8125 | 0.8170 / 0.7820 |
| **Variance** | 0.0123 / 0.0172 | 0.0107 / 0.0131 | 0.0103 / 0.0176 |
| **Std. Dev.** | 0.1108 / 0.1311 | 0.1034 / 0.1145 | 0.1014 / 0.1326 |

In the second stage, we evaluate the effectiveness of our proposed algorithmic refinements to **FullGrad-CAM++** and **L-CRP**. As shown in Figure 15 and Table 5, replacing single-detection gradient targeting with our multi-detection weighted objective in **Modified FullGrad-CAM++** substantially enhances spatial energy concentration and causal faithfulness: per-image EBPG increases from 0.9331 to **0.9836** (per-object from 0.9153 to **0.9490**), Deletion drops from 0.1324 to **0.1202** (per-object from 0.1163 to **0.0922**), Insertion improves from 0.6046 to **0.6321**, and d-Deletion decreases from 0.3380 to **0.3085**. Visually, the refined algorithm captures distant, small-scale human instances that were weakly activated in the standard formulation while suppressing background artifacts (Figure 15).

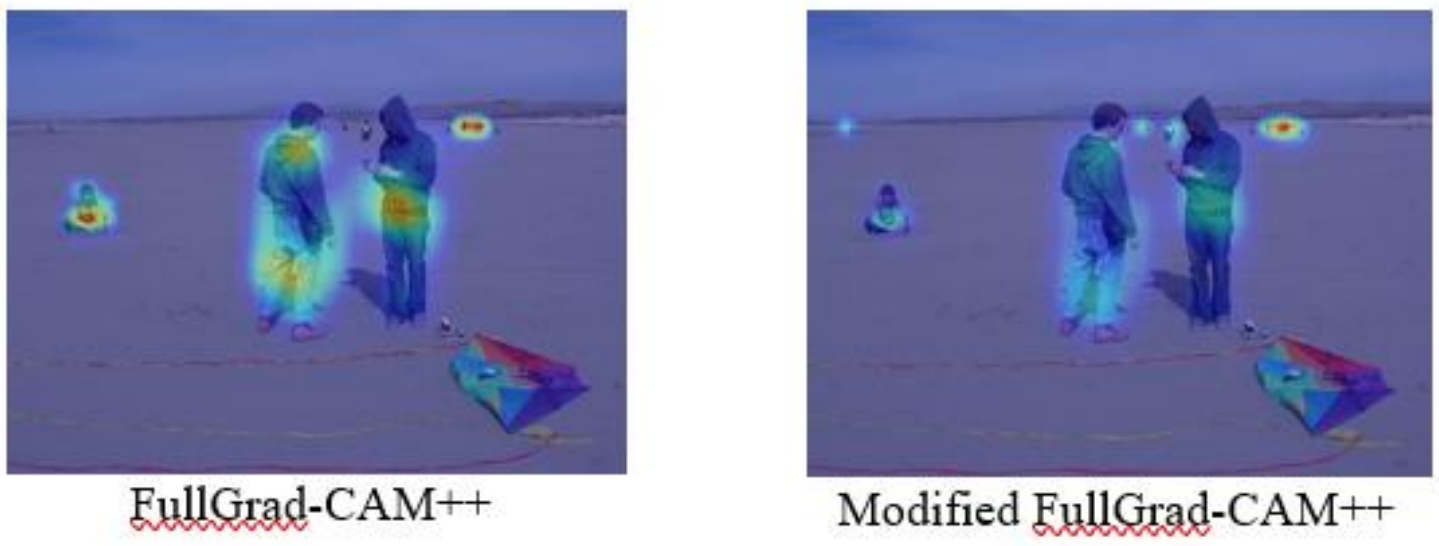

*Figure 15: Qualitative comparison between standard FullGrad-CAM++ and the proposed Modified FullGrad-CAM++, demonstrating improved coverage of small instances and reduced background noise.*

*Table 5: Quantitative comparison between standard FullGrad-CAM++ and the proposed Modified FullGrad-CAM++.*

| **Metric** | **Standard FullGrad-CAM++ (Img / Obj)** | **Modified FullGrad-CAM++ (Img / Obj)** |
| --- | --- | --- |
| **PG (↑)** | **0.9988 / 0.9950** | **0.9988 / 0.9950** |
| **EBPG (↑)** | 0.9331 / 0.9153 | **0.9836 / 0.9490** |
| **Deletion (↓)** | 0.1324 / 0.1163 | **0.1202 / 0.0922** |
| **Insertion (↑)** | 0.6046 / 0.5746 | **0.6321 / 0.6029** |
| **Confidence Drop (↓)** | 0.4735 / 0.5057 | **0.4394 / 0.4947** |
| **d-Deletion (↓)** | 0.3380 / 0.3424 | **0.3085 / 0.3134** |
| **Min-Subset (↓)** | **0.5193 / 0.7047** | 0.5273 / 0.7164 |
| **d-Min-Subset (↓)** | 0.1935 / 0.2205 | **0.1812 / 0.1982** |
| **Mean** | 0.7350 / 0.6994 | **0.7547 / 0.7165** |
| **Variance** | 0.0328 / 0.0496 | 0.0335 / 0.0527 |
| **Std. Dev.** | 0.1810 / 0.2228 | 0.1830 / 0.2295 |

Similarly, Figure 16 and Table 6 demonstrate the impact of our CRP-guided non-negative post-processing filter on **L-CRP**. By suppressing inhibitory negative relevance regions, **Modified L-CRP** achieves consistent improvements across all eight evaluation metrics simultaneously: per-image PG rises from 0.9683 to **0.9970** (per-object from 0.9602 to **0.9925**), EBPG jumps from 0.7475 to **0.8136** (per-object from 0.5804 to **0.6736**), Confidence Drop decreases from 0.1383 to **0.1169**, and Min-Subset improves from 0.2462 to **0.2136**.

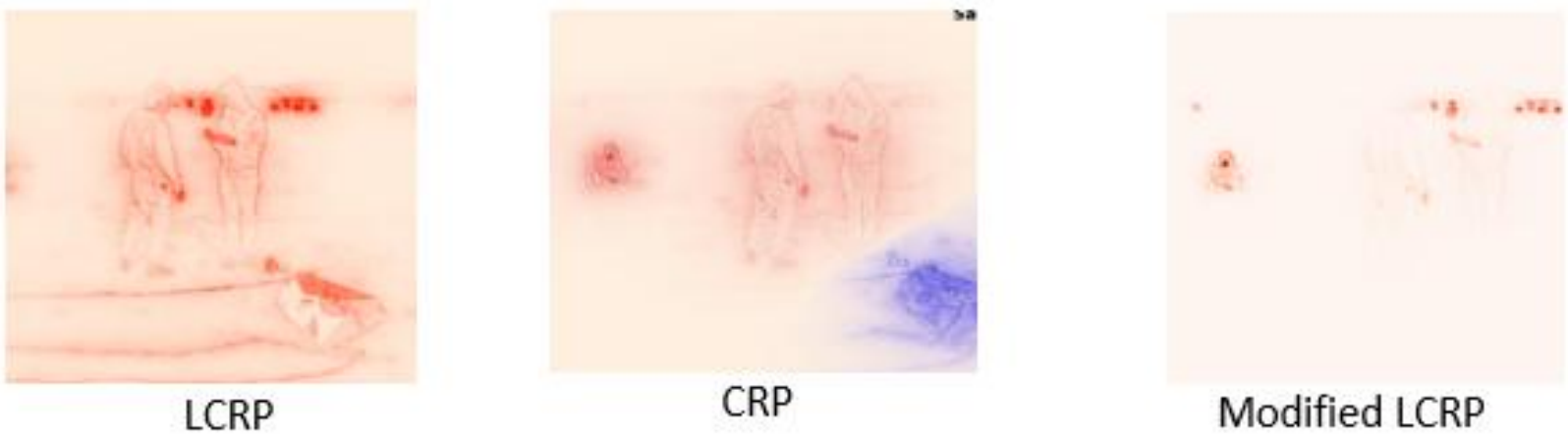

*Figure 16: Qualitative comparison of standard L-CRP, CRP, and the proposed Modified L-CRP, illustrating the elimination of negative background relevance and enhanced instance focus.*

*Table 6: Quantitative comparison between standard L-CRP and the proposed Modified L-CRP.*

| Metric | Standard L-CRP (Img / Obj) | Modified L-CRP (Img / Obj) |
| --- | --- | --- |
| **PG (↑)** | 0.9683 / 0.9602 | **0.9970 / 0.9925** |
| **EBPG (↑)** | 0.7475 / 0.5804 | **0.8136 / 0.6736** |
| **Deletion (↓)** | 0.0772 / 0.0608 | **0.0747 / 0.0559** |
| **Insertion (↑)** | 0.6383 / 0.6173 | **0.6406 / 0.6218** |
| **Confidence Drop (↓)** | 0.1383 / 0.2135 | **0.1169 / 0.1823** |
| **d-Deletion (↓)** | 0.2296 / 0.2119 | **0.2072 / 0.1809** |
| **Min-Subset (↓)** | 0.2462 / 0.2973 | **0.2136 / 0.2510** |
| **d-Min-Subset (↓)** | 0.1267 / 0.1181 | **0.1193 / 0.1035** |
| **Mean** | 0.8170 / 0.7820 | **0.8399 / 0.8143** |
| **Variance** | 0.0103 / 0.0176 | **0.0101 / 0.0146** |
| **Std. Dev.** | 0.1014 / 0.1326 | **0.1006 / 0.1207** |

Based on these comprehensive evaluations, **Modified FullGrad-CAM++**, **Modified L-CRP**, and **DMFPP** were selected as the three complementary paradigm representatives for the multi-source fusion stage. Table 7 summarizes their side-by-side baseline performance within the fusion pipeline, highlighting their distinct strengths across spatial energy concentration (Modified FullGrad-CAM++), compact causal fidelity (Modified L-CRP), and perturbation sensitivity (DMFPP).

Note that to ensure an unbiased evaluation of the multi-source fusion pipeline, the three selected paradigm representatives and all subsequent fusion strategies (Tables 7–9) were evaluated on an independent 100-image multi-object test subset from MS COCO 2017, which accounts for the slight numerical variations compared to Tables 5–6.

*Table 7: Summary of quantitative performance for the three selected paradigm representatives entering the multi-source fusion stage.*

| Metric | Modified FullGrad-CAM++ (Img / Obj) | Modified L-CRP (Img / Obj) | DMFPP (Img / Obj) |
| --- | --- | --- | --- |
| **PG (↑)** | 0.9946 / 0.9900 | **0.9970 / 0.9925** | 0.5228 / 0.2886 |
| **EBPG (↑)** | **0.9580 / 0.9430** | 0.8136 / 0.6736 | 0.3572 / 0.1986 |
| **Deletion (↓)** | 0.1232 / 0.0970 | **0.0747 / 0.0559** | 0.1145 / 0.1064 |
| **Insertion (↑)** | 0.6311 / 0.6023 | **0.6406 / 0.6218** | 0.6344 / 0.5861 |
| **Confidence Drop (↓)** | 0.4421 / 0.5035 | **0.1169 / 0.1823** | 0.3621 / 0.4155 |
| **d-Deletion (↓)** | 0.2548 / 0.2358 | **0.2072 / 0.1809** | 0.3843 / 0.3625 |
| **Min-Subset (↓)** | 0.5002 / 0.6949 | **0.2136 / 0.2510** | 0.2199 / 0.2552 |
| **d-Min-Subset (↓)** | 0.1597 / 0.1551 | **0.1193 / 0.1035** | 0.1366 / 0.1307 |

## 4.4. Comparative Analysis of Baseline and Selected Methods

### 4.4.1. Qualitative Comparison of Selected Paradigm Representatives

Qualitative inspection of the generated saliency maps reveals that different explainability paradigms highlight distinct structural patterns of importance within multi-object scenes. These visual differences stem directly from the underlying mathematical mechanisms of each family: gradient-based methods measure output sensitivity to intermediate convolutional features, perturbation-based techniques probe black-box behavioral responses under input masking, and relevance-propagation methods redistribute prediction scores backward through network layers.

Comparing the three selected paradigm representatives (Figure 17), **Modified FullGrad-CAM++** establishes strong spatial focus across target human instances—including smaller peripheral subjects—though its continuous gradient activations occasionally extend slightly into adjacent boundary regions. In contrast, **Modified L-CRP** produces highly compact, sparse attribution maps with virtually zero background activation, isolating core discriminative features. Meanwhile, **DMFPP** captures the holistic silhouette and structural coherence of detected instances, albeit with smoother, more uniform spatial intensity distributions.

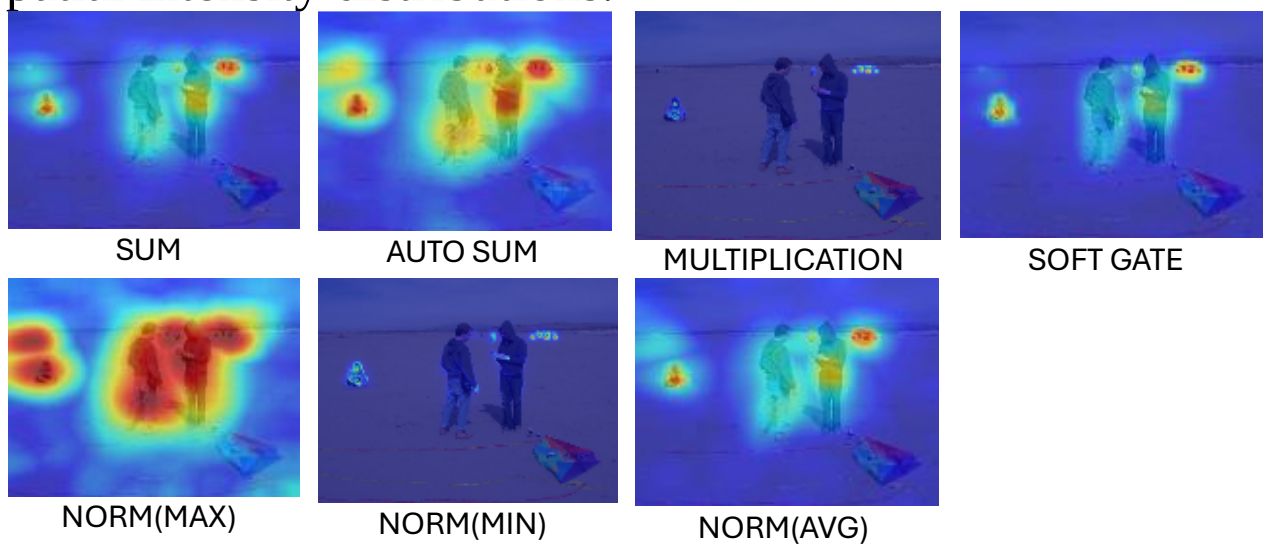

*Figure 17: Qualitative comparison of instance-level heatmaps generated by the three selected paradigm representatives (Modified L-CRP, Modified FullGrad-CAM++, and DMFPP) on multi-person scenes.*

These qualitative observations confirm that explanation quality cannot be judged solely by the visual intensity or spatial extent of activated regions. A broadly distributed heatmap does not necessarily imply comprehensive causal relevance, nor does a highly localized, sparse map guarantee superior performance across all perturbation tests. Consequently, rigorous multi-metric quantitative evaluation is essential to complement visual inspection.

### 4.4.2. Quantitative Results of the Baseline Methods

Eight metrics were used for quantitative comparison: Pointing Game, Energy-Based Pointing Game, Deletion, Insertion, Confidence Drop, d-Deletion, Min-Subset, and d-Min-Subset. These metrics assess different aspects of explanation quality, and their results must be interpreted according to the preferred direction of each metric.

The evaluation results indicate that none of the baseline methods achieves absolute superiority across all metrics. For example, LIME obtained high Pointing Game scores in the recorded evaluations, whereas other methods exhibited different performance patterns on certain deletion- and insertion-based metrics. These differences indicate that superior point-based localization alone does not guarantee greater faithfulness of an explanation map to the model's decision-making process. Accordingly, the baseline methods selected for the subsequent fusion stage were not chosen on the basis of a single metric. Instead, the selection emphasized differences in explanation-generation mechanisms and performance patterns, with the aim of incorporating complementary sources of information.

## 4.5. Evaluation of Explanation Map Fusion Strategies

### 4.5.1. Comparison of Fusion Strategies

Following the selection of Modified FullGrad-CAM++, Modified L-CRP, and DMFPP as complementary paradigm representatives, their instance-level attribution maps were combined using six baseline ensemble configurations—Additive Fusion (Sum), Element-Wise Multiplicative Fusion (Multiplication), Dynamic Quality Weighting (Auto Sum), and NormEnsemble in three statistical modes (NORM(Mean), NORM(Max), and NORM(Min))—alongside our proposed **Adaptive Soft Gate** mechanism.

Each fusion operator exhibits distinct aggregation behavior. Additive fusion and NORM(Max) aggregate salient activations inclusively to maximize object coverage, whereas Multiplication and NORM(Min) act as intersection-like operators that highlight only regions of simultaneous multi-source agreement. Meanwhile, Auto Sum assigns global image-level quality weights, whereas our **Adaptive Soft Gate** computes spatially varying pixel-wise gates governed by local activation magnitudes and pairwise spatial dispersion.

Figure 18 and Table 8 present the qualitative heatmaps and quantitative results for all seven fusion strategies in the unnormalized baseline setting. In the absence of statistical scale alignment, ensemble outputs are heavily skewed by the raw numerical ranges of the input maps. Specifically, while NORM(Max) and Multiplication achieve high Pointing Game scores (**0.9544 / 0.9403** and **0.9404 / 0.9204**, respectively), this strong peak localization is accompanied by degraded causal faithfulness (e.g., high Confidence Drop of 0.4501 / 0.4955 for NORM(Max)) and elevated inter-metric variance. Conversely, NORM(Min) achieves the lowest Deletion (**0.0952 / 0.0731**) and Confidence Drop (**0.2983 / 0.3907**) in the unnormalized regime by isolating high-agreement core pixels, but suffers in Min-Subset compactness (0.5427 / 0.7168). Visually, unnormalized fusion maps exhibit either severe thermal saturation (NORM(Max), Auto Sum) or excessive signal attenuation (Multiplication, NORM(Min)).

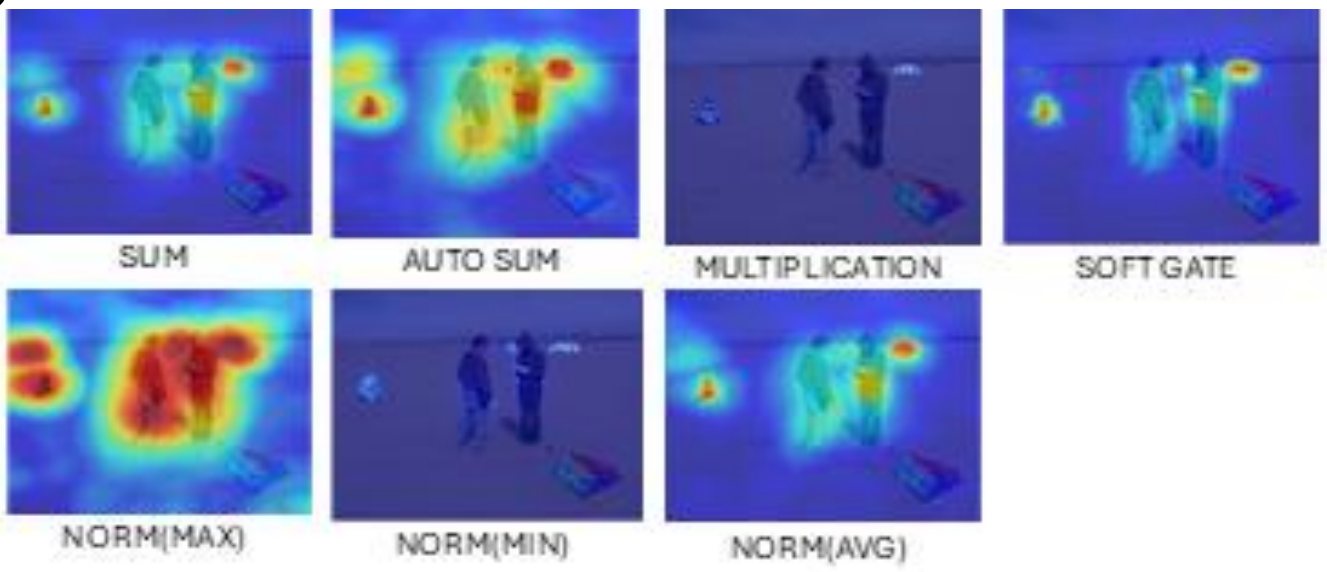

*Figure 18: Qualitative comparison of fused saliency maps across baseline ensemble operators and the proposed Adaptive Soft Gate in the unnormalized setting.*

*Table 8: Quantitative comparison of multi-source XAI fusion strategies in the unnormalized setting (evaluated at the per-image and per-object levels). Best values per row are highlighted in **bold**.*

| Metric | Sum (Img / Obj) | Multiplication (Img / Obj) | Auto Sum (Img / Obj) | NORM(Mean) (Img / Obj) | NORM(Max) (Img / Obj) | NORM(Min) (Img / Obj) | Soft Gate (Img / Obj) |
|---|---|---|---|---|---|---|---|
| **PG (↑)** | 0.8855 / 0.8209 | 0.9404 / 0.9204 | 0.8710 / 0.8284 | 0.8883 / 0.8284 | **0.9544 / 0.9403** | 0.9282 / 0.9005 | 0.8958 / 0.8209 |
| **EBPG (↑)** | 0.7804 / 0.7656 | 0.7490 / 0.7372 | 0.7910 / **0.7720** | 0.7799 / 0.7654 | **0.7937** / 0.7715 | 0.7506 / 0.7388 | 0.7699 / 0.7565 |
| **Deletion (↓)** | 0.1034 / 0.0775 | 0.0969 / 0.0743 | 0.1043 / 0.0787 | 0.1048 / 0.0780 | 0.1037 / 0.0788 | **0.0952 / 0.0731** | 0.0991 / 0.0755 |
| **Insertion (↑)** | 0.6643 / 0.6276 | 0.6082 / 0.6013 | **0.6752 / 0.6328** | 0.6626 / 0.6278 | 0.6737 / 0.6318 | 0.6147 / 0.6045 | 0.6449 / 0.6200 |
| **Confidence Drop (↓)** | 0.4017 / 0.4612 | 0.3204 / 0.4364 | 0.4121 / 0.4736 | 0.4137 / 0.4640 | 0.4501 / 0.4955 | **0.2983 / 0.3907** | 0.3800 / 0.4069 |
| **d-Deletion (↓)** | **0.2115 / 0.1966** | 0.2318 / 0.2022 | 0.2239 / 0.2019 | 0.2141 / 0.1969 | 0.2221 / 0.2020 | 0.2303 / 0.2011 | 0.2175 / 0.1970 |
| **Min-Subset (↓)** | 0.5116 / 0.7069 | 0.5393 / 0.7186 | 0.5319 / 0.7140 | **0.5044 / 0.7020** | 0.5321 / 0.7150 | 0.5427 / 0.7168 | 0.5164 / 0.7073 |
| **d-Min-Subset (↓)** | 0.1429 / 0.1357 | 0.1606 / 0.1439 | 0.1536 / 0.1384 | **0.1348 / 0.1285** | 0.1571 / 0.1413 | 0.1628 / 0.1408 | 0.1450 / 0.1338 |
| **Mean** | 0.7449 / 0.7045 | 0.7436 / 0.7104 | 0.7389 / 0.7033 | 0.7449 / 0.7065 | 0.7446 / 0.7139 | **0.7455 / 0.7152** | 0.7441 / 0.7096 |
| **Variance** | **0.0190** / 0.0378 | 0.0221 / 0.0422 | 0.0197 / 0.0390 | 0.0193 / 0.0379 | 0.0250 / 0.0450 | 0.0212 / 0.0397 | 0.0194 / **0.0362** |
| **Std. Dev.** | **0.1380** / 0.1945 | 0.1485 / 0.2054 | 0.1405 / 0.1976 | 0.1389 / 0.1947 | 0.1581 / 0.2121 | 0.1456 / 0.1992 | 0.1393 / 0.1903 |

### 4.5.2. Effect of Normalization on Fusion Results

Because different explainability paradigms generate attribution maps with heterogeneous numerical ranges and skewness, directly combining raw maps renders the fusion process vulnerable to scale dominance. Under such conditions, a broadly distributed map with larger numerical values overwhelms sparser, high-precision attributions, even when its causal faithfulness is inferior.

To resolve this statistical mismatch, all seven fusion strategies were evaluated under **power normalization** ($\Phi'_{i,j} = \left(\tilde{\Phi}_{i,j}\right)^{\gamma}$), as shown in Figure 19 and Table 9. Comparing Table 9 against the unnormalized baseline in Table 8 demonstrates that power normalization effectively compresses extreme activation outliers, amplifies mid-range structural evidence, and prevents thermal saturation across the fused maps. Following power normalization, extreme disparities in Pointing Game scores are moderated, while Deletion, Insertion, and d-Min-Subset scores improve across the majority of ensemble configurations. Visually, background dispersion is substantially reduced and object boundaries become sharper and more coherent (Figure 19). Nevertheless, the results confirm that normalization alone does not eliminate the differences among aggregation operators, as the fusion mechanism itself governs how shared and complementary evidence is preserved across spatial regions.

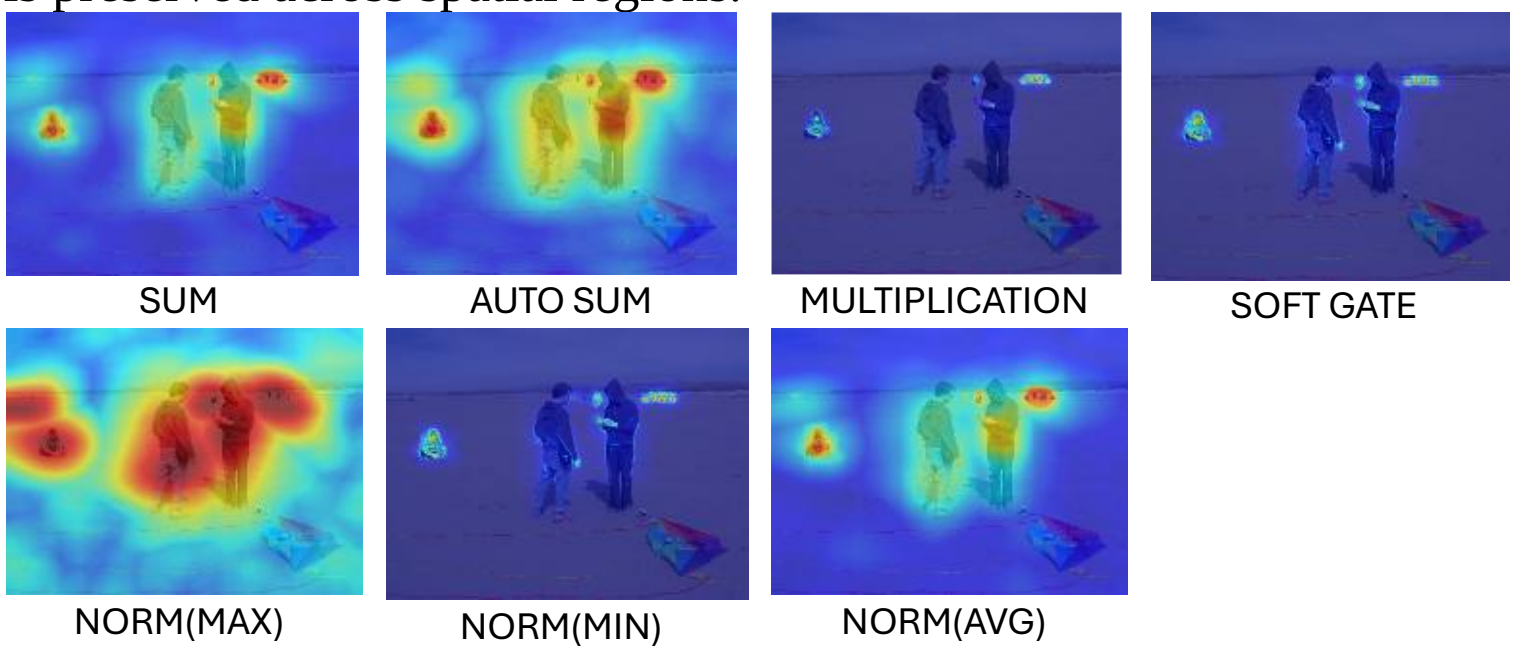

*Figure 19: Qualitative comparison of fused saliency maps across baseline ensemble operators and the proposed Adaptive Soft Gate using power normalization.*

*Table 9: Quantitative comparison of multi-source XAI fusion strategies using power normalization (evaluated at the per-image and per-object levels). Best values per row are highlighted in **bold**.*

| Metric | Sum (Img / Obj) | Multiplication (Img / Obj) | Auto Sum (Img / Obj) | NORM(Mean) (Img / Obj) | NORM(Max) (Img / Obj) | NORM(Min) (Img / Obj) | Soft Gate (Img / Obj) |
|---|---|---|---|---|---|---|---|
| **PG (↑)** | 0.8871 / 0.8259 | 0.9325 / 0.8930 | 0.8908 / 0.8383 | 0.8895 / 0.8284 | **0.9525 / 0.9279** | 0.9220 / 0.8856 | 0.8786 / 0.7960 |
| **EBPG (↑)** | 0.7871 / 0.7700 | 0.7506 / 0.7390 | **0.7924 / 0.7720** | 0.7745 / 0.7608 | 0.7854 / 0.7641 | 0.7535 / 0.7419 | 0.7775 / 0.7622 |
| **Deletion (↓)** | 0.0999 / 0.0767 | 0.0962 / 0.0736 | 0.1010 / 0.0767 | 0.1018 / 0.0764 | 0.1024 / 0.0780 | **0.0945 / 0.0720** | 0.1015 / 0.0763 |
| **Insertion (↑)** | 0.6749 / 0.6330 | 0.6120 / 0.6033 | **0.6758 / 0.6336** | 0.6447 / 0.6188 | 0.6711 / 0.6311 | 0.6211 / 0.6080 | 0.6518 / 0.6235 |
| **Confidence Drop (↓)** | 0.4236 / 0.4704 | **0.3069** / 0.4039 | 0.4021 / 0.4651 | 0.3693 / 0.4323 | 0.4211 / 0.4839 | 0.3181 / **0.3888** | 0.4034 / 0.4307 |
| **d-Deletion (↓)** | **0.2118 / 0.1971** | 0.2308 / 0.2016 | 0.2243 / 0.2025 | 0.2184 / 0.1972 | 0.2269 / 0.2025 | 0.2283 / 0.1995 | 0.2186 / 0.1977 |
| **Min-Subset (↓)** | 0.5171 / 0.7116 | 0.5515 / 0.7193 | 0.5273 / 0.7120 | **0.5101 / 0.7047** | 0.5254 / 0.7134 | 0.5220 / 0.7070 | 0.5116 / 0.7074 |
| **d-Min-Subset (↓)** | 0.1406 / 0.1339 | 0.1732 / 0.1450 | 0.1532 / 0.1378 | 0.1396 / **0.1311** | 0.1465 / 0.1339 | 0.1458 / 0.1330 | **0.1372** / 0.1328 |
| **Mean** | 0.7445 / 0.7049 | 0.7421 / 0.7115 | 0.7439 / 0.7062 | 0.7462 / 0.7083 | 0.7483 / 0.7139 | **0.7485 / 0.7169** | 0.7420 / 0.7046 |
| **Variance** | 0.0204 / 0.0389 | 0.0220 / 0.0398 | 0.0199 / 0.0389 | **0.0185** / 0.0371 | 0.0233 / 0.0438 | 0.0200 / 0.0382 | 0.0193 / **0.0363** |
| **Std. Dev.** | 0.1427 / 0.1973 | 0.1483 / 0.1996 | 0.1410 / 0.1972 | **0.1360** / 0.1926 | 0.1527 / 0.2093 | 0.1416 / 0.1955 | 0.1388 / **0.1905** |

### 4.5.3. Evaluation of the Proposed Adaptive Soft Gate Method

A critical examination of Table 9 reveals a fundamental trade-off across static ensemble baselines: operators that aggressively favor spatial coverage—such as NORM(Max) and Auto Sum—achieve high Pointing Game (0.9525) or Insertion (0.6758) scores, but suffer from elevated background noise, higher Confidence Drop (0.4211–0.4839), and the largest cross-metric standard deviation (0.1527 / 0.2093 for NORM(Max)). Conversely, strict intersection operators such as Multiplication and NORM(Min) excel in Deletion (0.0945 / 0.0720) and Confidence Drop (0.3069), yet severely under-segment object structures, leading to poor Insertion (0.6120 / 0.6033) and degraded d-Min-Subset performance (0.1732 / 0.1450).

In contrast, our proposed Adaptive Soft Gate resolves this conflict and achieves the best per-image d-Min-Subset score (0.1372) as well as the lowest per-object variance (0.0363) and standard deviation (0.1905) across all evaluated methods under power normalization (alongside a highly competitive 0.1388 per-image standard deviation), while maintaining strong EBPG (0.7775 / 0.7622), Insertion (0.6518 / 0.6235), Deletion (0.1015 / 0.0763), and Min-Subset (0.5116 / 0.7074) performance.

This superior multi-criteria balance stems from four synergistic design mechanisms established in our framework: (1) **pixel-wise local arbitration**, which adapts source contributions across spatial locations rather than enforcing a single global rule over heterogeneous regions; (2) **statistical alignment via power normalization** paired with **data-driven calibration of $\tau$ (via binary search toward $\alpha \in [0.35, 0.40]$) and dispersion-scaled temperature $T = \gamma\sigma_{\text{ref}}$ ($\gamma \in [0.7, 0.8]$)**, which prevents scale dominance and tailors boundary smoothness to object scale and scene clutter; (3) **complementary integration of three distinct paradigms**—combining multi-instance gradient localization ($\Phi_e$), noise-filtered concept relevance ($\Phi_c$), and morphological perturbation sensitivity ($\Phi_d$); and (4) **inverse-dispersion weighting ($w_k \propto 1/\sigma_k$) with mean-source stabilization ($\lambda = 0.1$)** across cyclic pairwise maps, which down-weights diffuse combinations while retaining baseline causal support. Rather than artificially inflating a single metric at the expense of others, the Adaptive Soft Gate prevents any individual source from dominating or vanishing, yielding a stable, well-proportioned explanation profile across both localization and causal faithfulness dimensions.

### 4.5.4. Computational Complexity Analysis

To evaluate the scalability of the proposed framework, we analyze the asymptotic time and memory complexity of the three constituent explanation sources and the ensemble fusion operators:

Modified FullGrad-CAM++: Computing multi-detection gradients across $\boldsymbol{B}$ target bounding boxes, $\boldsymbol{D}$ target convolutional layers, $\boldsymbol{H} \times \boldsymbol{W}$ feature dimensions, and $\boldsymbol{K}$ top-ranked valid detections incurs a time complexity of $\boldsymbol{\mathcal{O}}(\boldsymbol{B} \times \boldsymbol{D} \times \boldsymbol{H} \times \boldsymbol{W} \times \boldsymbol{K})$ (plus $\boldsymbol{\mathcal{O}}(\boldsymbol{N} \log \boldsymbol{N})$ for sorting $\boldsymbol{N}$ candidate proposals) and a memory complexity of $\boldsymbol{\mathcal{O}}\left((\boldsymbol{D} + \boldsymbol{B}) \times \boldsymbol{H} \times \boldsymbol{W}\right)$.

Modified L-CRP: Propagating conditional relevance across $\boldsymbol{L}$ network layers and $\boldsymbol{C}$ channels with $\boldsymbol{K}$ CRP refinement parameters requires $\boldsymbol{\mathcal{O}(L \times C \times H \times W \times K)}$ time and $\boldsymbol{\mathcal{O}(L \times C \times H \times W)}$ memory.

DMFPP: Generating and evaluating $\boldsymbol{N}$ multi-scale morphological masks across $\boldsymbol{M}$ detected objects with $\boldsymbol{P}$-vertex polygon IoU matching incurs $\boldsymbol{\mathcal{O}\big(N \times (H \times W + M \times P)\big)}$ time and $\boldsymbol{\mathcal{O}(N \times H \times W)}$ memory, making black-box perturbation the primary computational bottleneck.

Multi-Source Fusion Overhead: Given the precomputed base maps ($\boldsymbol{T}_{\text{total}} = \boldsymbol{T}_{\text{CRP}} + \boldsymbol{T}_{\text{FullGrad}} + \boldsymbol{T}_{\text{DMFPP}} + \boldsymbol{T}_{\text{combine}}$), Table 10 summarizes the additional time complexity introduced by each fusion operator.

*Table 10: Asymptotic computational time complexity of the multi-source fusion operators for an image of spatial resolution $\boldsymbol{H \times W}$ and $\boldsymbol{K}$ input sources.*

| Fusion Strategy | Additional Time Complexity | Operational Mechanism |
| --- | --- | --- |
| Additive Fusion (Sum) | $\boldsymbol{\mathcal{O}(H \times W)}$ | Element-wise pixel summation |
| Multiplicative Fusion | $\boldsymbol{\mathcal{O}(H \times W)}$ | Element-wise pixel multiplication |
| NormEnsemble (Mean / Max / Min) | $\boldsymbol{\mathcal{O}(K \times H \times W)}$ | Statistical aggregation across $\boldsymbol{K}$ normalized maps |
| Auto Sum (Dynamic Weighting) | $\boldsymbol{\mathcal{O}(H \times W)}$ | Global weight computation from spatial map statistics |
| Two-Source Adaptive Soft Gate | $\boldsymbol{\mathcal{O}(H \times W + \log(H \times W))}$ | Sigmoid gating and binary search for adaptive threshold $\boldsymbol{\tau}$ |
| Three-Source Adaptive Soft Gate | $\boldsymbol{\mathcal{O}(3 \times H \times W)}$ | Three cyclic soft gates and inverse-dispersion weighting |

As shown in Table 10, the proposed Three-Source Adaptive Soft Gate operates in strictly linear time $\boldsymbol{\mathcal{O}(3 \times H \times W)}$ with respect to image resolution, adding negligible computational overhead compared to the base attribution methods while substantially improving multi-criteria stability.

## 4.6. Summary of Experimental Results

Synthesizing the quantitative and qualitative evaluations across all experimental stages yields four principal findings:

1. **Inherent Trade-offs Across Baseline Paradigms:** No single post-hoc explainability method achieves universal superiority across localization, causal faithfulness, and compactness. Gradient-based methods provide rapid execution and strong peak localization (PG near $1.0$) but exhibit higher spatial dispersion; relevance-propagation techniques deliver compact, low-deletion attributions but require filtering against negative background artifacts; and perturbation-based methods capture direct input–output sensitivity at the cost of smoother spatial boundaries and higher computational complexity.
2. **Effectiveness of Methodological Refinements:** Our multi-detection weighted objective in **Modified FullGrad-CAM++** and CRP-guided non-negative filtering in **Modified L-CRP** substantially improve spatial energy concentration (EBPG reaching **0.9836** and **0.8136**, respectively) and causal faithfulness (reducing Deletion and Confidence Drop) while adding negligible runtime overhead (~18 minutes per 100 images). Together with **DMFPP**, these refined methods establish a complementary triad of attribution sources for ensemble fusion.

3. **Critical Role of Power Normalization:** Combining unnormalized saliency maps introduces severe scale bias. Applying power normalization prior to fusion compresses extreme activation peaks, suppresses background saturation, and aligns heterogeneous statistical distributions across all ensemble operators.
4. **Multi-Metric Stability of the Adaptive Soft Gate:** While static ensemble operators polarize performance—either maximizing coverage at the expense of faithfulness (NORM(Max)) or enforcing strict intersection at the cost of object completeness (NORM(Min))—our proposed **Adaptive Soft Gate** dynamically balances these competing objectives at the pixel level. It achieves the lowest per-object standard deviation (**0.1905**) and best per-image d-Min-Subset score (**0.1372**) under power normalization, while introducing only linear $\mathcal{O}(3 \times H \times W)$ fusion overhead.

## 5. Conclusion

This study presented a unified, multi-criteria framework for evaluating, refining, and adaptively fusing visual explanations for the YOLOv8 object detector in complex multi-object scenarios. Moving beyond qualitative heatmap inspection or single-metric rankings, we adapted twelve diverse post-hoc explainability methods—spanning gradient/activation-based, perturbation-based, and relevance-propagation paradigms—to the multi-scale, anchor-free architecture of YOLOv8 using instance-specific target formulations and IoU-guided prediction matching. By evaluating all methods across eight complementary quantitative metrics at both the per-image and per-object levels, our empirical analysis exposed a structural trade-off between spatial localization accuracy and causal faithfulness in multi-instance object detection.

To address the limitations of individual explainers, we first introduced two targeted algorithmic refinements: a multi-instance weighted objective for FullGrad-CAM++ that overcomes single-detection gradient dilution for small and co-occurring objects, and a CRP-conditioned post-processing filter for L-CRP that eliminates inhibitory negative relevance and background clutter. Furthermore, to reconcile the conflict between localization and faithfulness across paradigms, we proposed the Adaptive Soft Gate, a three-source spatially varying fusion mechanism integrating Modified FullGrad-CAM++, Modified L-CRP, and DMFPP. By coupling pixel-wise sigmoid gating with binary-search-based adaptive thresholding ($\tau$), dispersion-scaled temperature control ($T$), and **inverse-dispersion** pairwise weighting ($w_k$) under power normalization, the proposed framework prevents single-source dominance and achieves a significantly more stable, well-proportioned multi-criteria explanation profile than individual methods or static ensemble baselines.

Despite these contributions, several limitations warrant consideration and define promising directions for future research:

- **Cross-Category and Cross-Architecture Generalization:** Because perturbation-based explainers and instance-level deletion/insertion metrics incur substantial computational cost, our quantitative benchmark focused on **curated 100-image multi-instance subsets** of the person class using YOLOv8s on MS COCO 2017. Future work should extend this evaluation across all 80 MS COCO categories, domain-specific datasets (e.g., medical imaging and autonomous driving), and alternative detector families, including two-stage architectures (Faster R-CNN) and Vision Transformers (DETR, RT-DETR).
- **Learnable End-to-End Soft Gating:** While the proposed Adaptive Soft Gate determines gating parameters $(\tau, T, w_k)$ statistically in a post-hoc, training-free manner, future studies can explore lightweight auxiliary gating networks trained end-to-end to predict optimal pixel-wise fusion weights directly from intermediate detector features.
- **Explanation-Guided Detector Training:** Currently, our framework operates strictly as a post-hoc diagnostic **and** interpretability tool. A compelling direction for future work is to embed spatial localization and causal faithfulness constraints directly into the detector's optimization objective during training:

$$\mathcal{L}_{\text{Total}} = \mathcal{L}_{\text{Detection}} + \lambda_1 \mathcal{L}_{\text{Localization}} + \lambda_2 \mathcal{L}_{\text{Faithfulness}}$$

Enabling explanation-guided learning could foster inherently interpretable object detectors that rely less on spurious background correlations and exhibit greater robustness in safety-critical deployments.

# Statements and Declarations

**Funding**

The authors did not receive support from any organization for the submitted work.

**Competing Interests**

The authors have no relevant financial or non-financial interests to disclose.

**Ethics Approval**

This study involved secondary computational analysis of publicly available MS COCO 2017 images and annotations. No human participants were recruited or contacted, and no intervention or direct data collection involving participants was conducted.

**Consent to Participate**

Not applicable. No human participants were recruited or enrolled in this study.

**Consent for Publication**

Not applicable.

**Data Availability**

The datasets analyzed during the current study are publicly available from the Microsoft Common Objects in Context (MS COCO 2017) repository (https://cocodataset.org/). The image identifiers corresponding to the two independently curated 100-image subsets used in this study are provided in Supplementary Table S1.

**Code Availability**

The custom code developed for the proposed methods and the scripts used to perform the experiments are available from the corresponding author upon reasonable request.

**Authors' Contributions**

FatemehSadat Seyedmomeni: Conceptualization, Methodology, Software, Investigation, Formal analysis, Visualization, Writing – original draft. MohammadAli Keyvanrad: Supervision, Conceptualization, Validation, Writing – review & editing. Both authors read and approved the final manuscript.